\documentclass{article}

\PassOptionsToPackage{numbers,sort&compress}{natbib}
\usepackage[preprint]{neurips_2026}

\usepackage[utf8]{inputenc}
\usepackage[T1]{fontenc}

\usepackage{arydshln}
\usepackage[dvipsnames,table]{xcolor}
\usepackage{graphicx}
\usepackage{amsmath}
\usepackage{amssymb}
\usepackage{amsfonts}
\usepackage{booktabs}
\usepackage{tabularx}
\usepackage{multirow}
\usepackage{float}
\usepackage{placeins}
\usepackage{etoolbox}
\usepackage{xspace}
\usepackage{nicefrac}
\usepackage{microtype}
\usepackage[shortlabels,inline]{enumitem}
\usepackage[hyphens]{url}
\definecolor{linkblue}{rgb}{0.21,0.49,0.74}
\usepackage[breaklinks,colorlinks,allcolors=linkblue]{hyperref}

\newtoggle{showprojectpage}
\makeatletter
\if@anonymous\togglefalse{showprojectpage}\else\toggletrue{showprojectpage}\fi
\makeatother

\newtoggle{showchecklist}
\makeatletter
\if@preprint\togglefalse{showchecklist}\else\toggletrue{showchecklist}\fi
\makeatother

\title{A Latte of Physics: Predicting Latte Art from Novel Pouring Motions}

\author{%
  \textbf{Haibing Wu}$^{1*}$\quad
  \textbf{Zefeng Chen}$^{1*}$\quad
  \textbf{Guangming Wang}$^{1\dagger}$\quad
  \textbf{Wanli Ma}$^{1}$\quad
  \textbf{Rundong Yuan}$^{1}$\\
  \textbf{Yixiong Jing}$^{1}$\quad
  \textbf{Hao Ni}$^{2}$\quad
  \textbf{Rui Song}$^{3}$\quad
  \textbf{Olaf Wysocki}$^{1}$\quad
  \textbf{Brian Sheil}$^{4}$\\[4pt]
  $^{1}$University of Cambridge\quad
  $^{2}$Peking University\quad
  $^{3}$NVIDIA\quad
  $^{4}$University of Galway\\[2pt]
  {\small $^{*}$Equal contribution\quad $^{\dagger}$Corresponding author}
}

\begin{document}

\maketitle

\begin{abstract}

A longstanding goal in computer vision is to build predictive models of the physical world from limited visual observations. Despite remarkable progress in reproducing observed dynamics, existing vision-based predictive models often struggle to predict the outcomes of novel actions, particularly when the underlying physical interactions are largely unobserved and weakly constrained by visual evidence. To address this gap, we propose three complementary principles for designing predictive physical representations: physical expressiveness, visual calibratability, and predictive generalizability. We investigate these principles through action-conditioned latte-art prediction, a compelling testbed in which subtle changes in pouring actions produce markedly different surface patterns, yet the underlying fluid dynamics remain largely hidden from view. We instantiate these principles in LatteSim, a differentiable fluid simulator that integrates inertia-aware 3D pouring dynamics, conservative flow-to-surface transfer, and surface hydrodynamic evolution to capture the essential dynamics linking pouring actions to visible pattern evolution. Its surface model captures video-observable pattern evolution without resolving the unobservable 3D flow inside the cup, enabling calibration from short videos of elementary fluid interactions. By sharing general governing mechanisms across actions, LatteSim enables prediction under novel pouring motions. Extensive real-world experiments demonstrate that LatteSim generalizes to long-horizon pouring sequences that produce intricate latte-art patterns, including Solid Heart, Stacked Tulip, Layered Heart, and Swan. LatteSim achieves an average SSIM of 0.757, compared with 0.675 for the strongest of three differentiable physics-based baseline configurations. More broadly, LatteSim illustrates how the proposed design principles can enhance the generalizability of action-conditioned physical models to novel actions, beyond reproducing observed dynamics.
\iftoggle{showprojectpage}{Project page: {\hypersetup{urlcolor=black}\url{https://lattesim.github.io/}}}{}


\end{abstract}

\begin{figure}[t]
    \centering
    \includegraphics[width=\textwidth]{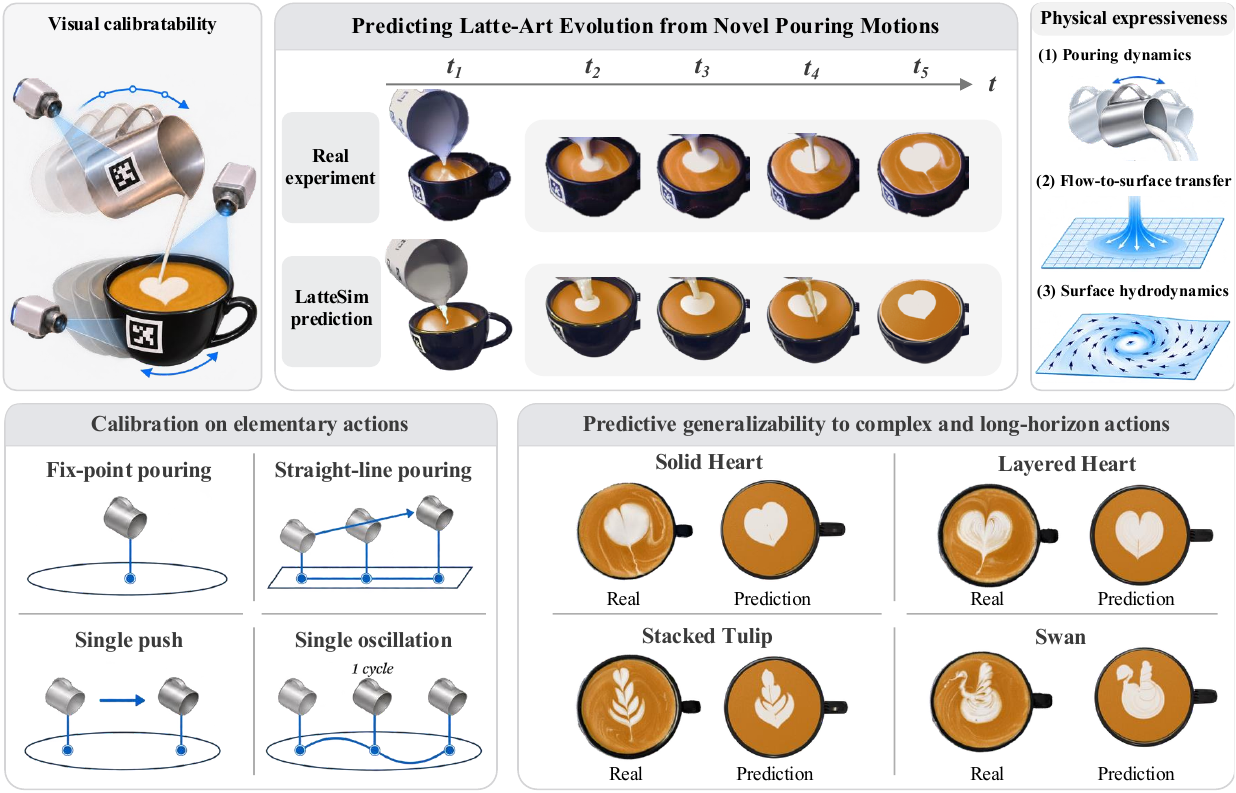}
    \caption{\textbf{From Visual Evidence to Predictive Physics: Three Principles Underlying LatteSim.}
    Predicting the outcomes of novel actions requires a representation that is \textbf{physically expressive}, capturing the essential mechanisms linking actions to outcomes; \textbf{visually calibratable}, with a compact set of unknowns matched to the available visual evidence; and \textbf{predictively generalizable}, encoding physical regularities shared across actions. LatteSim instantiates these principles through a causal chain from measured pouring motions to visible pattern evolution, coupling inertia-aware 3D pouring dynamics, conservative flow-to-surface transfer, and surface hydrodynamic evolution. Real-world experiments illustrate how these principles enable action-conditioned physical models to predict the consequences of novel, complex, long-horizon actions rather than merely reproduce observed dynamics.}
    \label{fig:teaser}
\end{figure}

\section{Introduction}
\label{sec:intro}

Latte art is painted with milk on a moving canvas of coffee. As milk pours into the cup, the falling stream either penetrates beneath the coffee surface or spreads across it to form visible white patterns. The induced flow further pushes, stretches, and reshapes previously formed patterns. Behind this visible surface evolution lies a cascade of tightly coupled fluid processes. Pitcher motion shapes the transient discharge and jet impact, while the ensuing competition between penetration and surface transport determines how much milk remains visible and how the pattern evolves. Conventional simulation must accurately specify the inflow, impact conditions, and effective material properties, such as density and viscosity. Video, however, captures mainly their visible consequences, providing only limited evidence about the internal liquid state and subsurface motion.

Inferring latent physical properties and predicting how physical scenes evolve from visual observations are longstanding problems in computer vision. Despite recent progress, predicting physical outcomes under novel interactions remains challenging when the governing properties and processes must be inferred indirectly from limited visual observations~\cite{tung2023physionpp,jiang2025phystwin}. Action-conditioned latte-art prediction makes this challenge especially acute: subtle variations in pouring motion can yield markedly different surface patterns, while the intervening fluid dynamics remain largely hidden. It therefore provides a challenging testbed for a central question: \textit{What principles should guide the design of a physical representation that can be calibrated from limited visual observations yet reliably predict the outcomes of novel actions?}

We identify three complementary principles for designing such predictive physical representations. First, \textit{physical expressiveness} requires the model to capture the essential mechanisms that link actions to observable outcomes. Second, \textit{visual calibratability} requires a compact parameterization whose unknown degrees of freedom are matched to the information available in limited visual observations, allowing them to be effectively constrained. Third, \textit{predictive generalizability} requires the calibrated model to preserve physical regularities shared across actions, enabling prediction under novel motions without action-specific retuning.

Guided by these principles, we introduce \emph{LatteSim}, an action-conditioned differentiable fluid simulator that models the causal chain from measured pouring motions to visible pattern evolution (Fig.~\ref{fig:teaser}). LatteSim combines three physical components. \emph{Inertia-aware pouring dynamics} predicts transient discharge and jet motion from pitcher motion and the evolving internal liquid state. \emph{Conservative flow-to-surface transfer} maps the incident mass and momentum into the receiving surface layer. \emph{Surface hydrodynamic evolution} then transports and deforms the visible milk pattern without resolving the full 3D flow inside the cup. This causal decomposition preserves the essential action-to-pattern dynamics while aligning each group of unknowns with observable evidence: pouring parameters are constrained by discharge and jet motion, while transfer and surface parameters are constrained by visible deposition and pattern evolution. By encoding physical interaction dynamics shared across pouring actions rather than overfitting individual trajectories, the representation enables a single calibrated model to generalize to novel actions.

Our main contributions are summarized as follows:
\begin{itemize}
    \item We propose three complementary design principles, \textit{physical expressiveness}, \textit{visual calibratability}, and \textit{predictive generalizability}, to guide the construction of physical models that can be calibrated from limited visual observations yet predict the consequences of novel actions.

    \item We introduce \emph{LatteSim}, a unified differentiable fluid simulator that predicts visible pattern evolution directly from measured pitcher and cup motions by coupling inertia-aware 3D pouring dynamics, conservative flow-to-surface transfer, and surface hydrodynamic evolution.

    \item Real-world experiments demonstrate that LatteSim, calibrated only on short videos of elementary interactions, generalizes to novel, long-horizon pouring sequences. LatteSim achieves an average SSIM of 0.757, compared with 0.675 for the strongest of three differentiable physics-based baseline configurations.
\end{itemize}

\begin{figure*}[t]
    \centering
    \includegraphics[width=\textwidth]{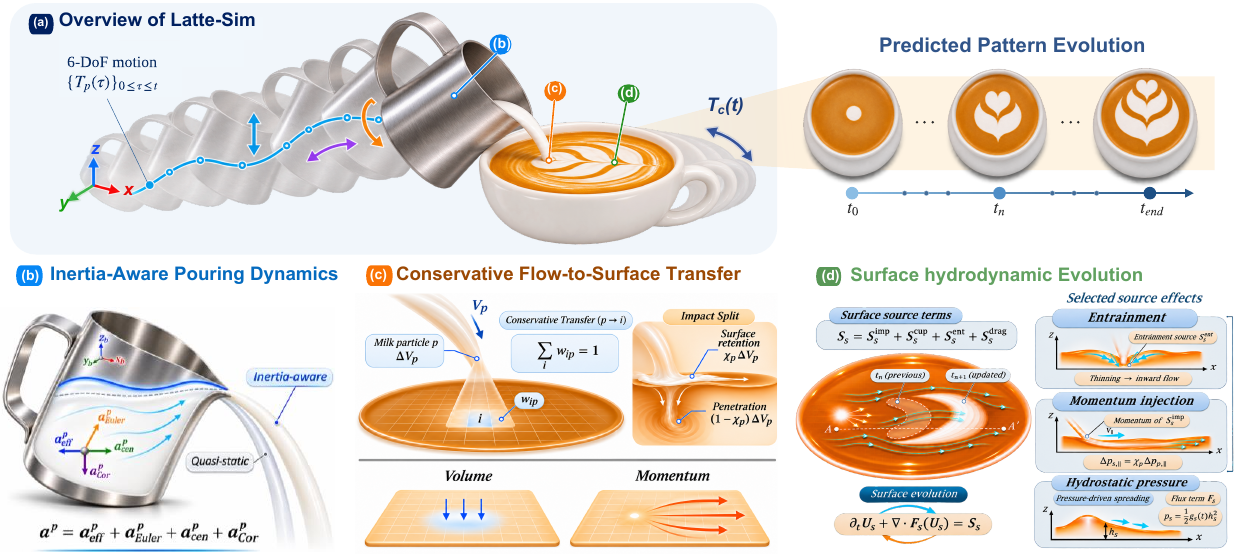}
    \caption{\textbf{LatteSim: Action-conditioned differentiable prediction from pouring motions to visible fluid patterns.}
    (a) \textbf{Overview of LatteSim.}
    Given the measured 6-DoF trajectories of the pitcher and cup, LatteSim models the causal chain from pouring actions to the spatiotemporal evolution of visible latte-art patterns.
    (b) \textbf{Inertia-aware pouring dynamics.}
    A 3D particle model captures the inertial response of the internal liquid to time-varying pitcher translation and rotation, predicting history-dependent discharge and stream evolution without prescribed inflow.
    (c) \textbf{Conservative flow-to-surface transfer.}
    A first-crossing interface bridges the 3D pouring stream and the receiving surface layer by conservatively converting particle events into spatially resolved sources of total volume, milk volume, and momentum.
    (d) \textbf{Surface hydrodynamic evolution.}
    An evolving surface-layer model captures transport, spreading, and visible pattern deformation while accounting for penetrated liquid in a passive bulk ledger.}
    \label{fig:latte_sim_overview}
\end{figure*}

\section{Related work}
\label{sec:related_work}

\paragraph{Visual fluid reconstruction and prediction.}
Recovering fluid dynamics from visual observations is challenging because images only indirectly constrain the underlying physical states. Physics-informed neural representations jointly reconstruct fluid density and motion~\cite{chu2022pinf,hyfluid2023,cen2023physicsbased,pict2024}, while particle- and Gaussian-based representations improve temporally coherent transport and physical plausibility~\cite{xie2025fluidgs,du2025gaussfluids,lagrangiansplats2026,zhang2026gausmoke}. Simulation-integrated approaches further support physical parameter identification, simulation-ready asset extraction, and future prediction~\cite{li2023pacnerf,gao2025fluidnexus,zhao2026physicsdriven}. Despite this progress, reconstructing observed dynamics or re-simulating a scene does not establish predictive reliability under novel physical actions. LatteSim instead asks if a compact model calibrated on elementary interactions can predict real-world patterns under novel pouring motions.

\paragraph{Marbling and latte-art simulation.}
Fluid-art simulation has long studied the formation and manipulation of liquid-surface patterns. Digital marbling methods model flow-driven pigment transport~\cite{akgun2004marbledpaper,acar2006digitalmarbling,xu2008nondissipative,gazziro2018marbling}, use contour tracking and mathematical transformations to produce sharp, controllable patterns~\cite{ando2011vector,lu2012mathematical}, and increasingly examine the underlying interfacial physics~\cite{mcnair2024marangoni}. For latte art, Hu and Chi~\cite{hu2013digital} introduce interactive fluid-based painting, FluidLab~\cite{xian2023fluidlab} enables differentiable multimaterial simulation and manipulation, and Kong et al.~\cite{kong2025hierarchical} optimize spatiotemporal force fields for target-pattern generation. These methods advance generation and control but prescribe milk discharge rather than model how it emerges from pitcher motion. LatteSim instead formulates pattern formation as forward prediction conditioned on measured pouring motions, linking controllable actions to visual outcomes and supporting future robotic fluid manipulation and planning.

\section{Method}
\label{sec:method}

\subsection{Problem formulation}
\label{sec:problem-formulation}

Given the measured pitcher and cup trajectories and the initial liquid conditions,
LatteSim predicts the spatiotemporal evolution of the visible latte-art pattern. It
builds on three modeling insights (Fig.~\ref{fig:latte_sim_overview}(a)): transient
discharge should arise from the evolving liquid state inside the moving pitcher;
flow-to-surface transfer should conserve total volume, milk volume, and momentum; and
visible pattern dynamics can be modeled in an evolving surface layer, with penetrated
liquid accounted for in a passive bulk ledger. These insights define three
operators (Figs.~\ref{fig:latte_sim_overview}(b)--(d)):

\begin{gather}
\mathcal P_{t+\Delta t}
= \mathcal M_{\mu}\!\left(\mathcal P_t;\,T_p^{[t,t+\Delta t]}\right),
\label{eq:pouring-dynamics}\\
\mathcal E_t
= \mathcal H\!\left(\mathcal P_t,\mathcal P_{t+\Delta t};\,
T_{c\leftarrow p}^{[t,t+\Delta t]}\right),
\label{eq:jet-surface-coupling}\\
U_{t+\Delta t}
= \mathcal F_{\boldsymbol{\theta}_s}\!\left(
U_t;\,\mathcal E_t,T_c^{[t,t+\Delta t]}\right).
\label{eq:surface-evolution}
\end{gather}
Here, $T_p(t)=(R_p(t),o_p(t))$ and $T_c(t)=(R_c(t),o_c(t))$ are the measured
pitcher and cup poses in $\mathrm{SE}(3)$, and
$T_{c\leftarrow p}(t)=T_c(t)^{-1}T_p(t)$ is their relative pose; $[t,t+\Delta t]$
denotes a trajectory segment. $\mathcal P_t$, $\mathcal E_t$, and
$U_t=(U_{s,t},B_t)$ are the pitcher-frame particle state, cup-frame impact field,
and receiving state, with $U_{s,t}$ the evolving surface layer and $B_t$ the
passive bulk ledger. The initial states are $\mathcal P_0$ and $U_0$, and $\mu$
and $\boldsymbol{\theta}_s$ are the calibrated parameters. See
Appendix~\ref{app:method} for details.

\subsection{Inertia-aware pouring dynamics}
\label{sec:pouring-dynamics}

To predict history-dependent discharge without prescribing an inflow, the pouring
operator $\mathcal M_\mu$ simulates the milk inside and downstream of the moving
pitcher using a weakly compressible APIC-MPM
formulation~\cite{sulsky1994particle,jiang2015apic}. Milk is modeled as an effective Newtonian
fluid with
\begin{equation}
\begin{aligned}
    \sigma
    &=
        -K\left(J^{-\gamma}-1\right)I
        +
        2\mu\,
        \mathrm{dev}
        \!\left(
            \mathrm{sym}(\nabla v)
        \right)
        ,\\
    \tau
    &= J\sigma .
\end{aligned}
\label{eq:mpm-stress}
\end{equation}
Here, $J$ is the local volume ratio, $K$ the effective bulk modulus,
$\gamma=1.1$ the fixed compressibility exponent, and $\mu$ the effective dynamic
viscosity; $\sigma$ and $\tau=J\sigma$ are the Cauchy and Kirchhoff stresses,
respectively, with $\tau$ used for particle momentum updates.

The simulation is performed in the pitcher-attached frame. A particle at
pitcher-frame position $r$ and velocity $v$ experiences the effective acceleration
\begin{equation}
\begin{aligned}
a^{p}
&={}
\underbrace{R_p^\top(g-\ddot o_p)}_{a_{\mathrm{eff}}^{p}}
\;\underbrace{-\,\dot{\omega}_p\times r}_{a_{\mathrm{Euler}}^{p}}
\\[2pt]
&\quad\underbrace{-\,\omega_p\times(\omega_p\times r)}_{a_{\mathrm{cen}}^{p}}
\;\underbrace{-\,2\omega_p\times v}_{a_{\mathrm{Cor}}^{p}} .
\end{aligned}
\label{eq:pitcher-inertial-force}
\end{equation}
Here, $g$ is gravity in the world frame, while $\omega_p$ and $\dot\omega_p$ are
the angular velocity and acceleration in the pitcher frame, with
$[\omega_p]_\times=R_p^\top\dot R_p$. These terms allow the measured pitcher
motion and geometry to drive internal sloshing, discharge, and stream evolution.

\subsection{Conservative flow-to-surface transfer}
\label{sec:particle-mesh-transfer}

To connect the 3D particle jet to the depth-averaged surface model, the transfer
operator $\mathcal H$ performs a one-way conservative handoff at the moving
receiving surface. Over each transfer interval, $\mathcal C_t$ contains the
particles whose trajectories first cross this surface in the downward direction.
Each accepted event $p\in\mathcal C_t$ carries
\begin{equation}
    e_p =
    \left[
        \Delta V_p,\,
        \Delta V_p^{m},\,
        \Delta \mathbf p_p
    \right]^\top,
    \qquad
    \Delta e_i =
    {\textstyle\sum_{p\in\mathcal C_t}} W_{ip}e_p ,
\label{eq:conservative-handoff}
\end{equation}
where the components represent total volume, milk volume, and 3D momentum.
Quadratic B-spline weights are normalized over valid receiving cells so that
$\sum_i W_{ip}=1$, conserving all three quantities while retaining the spatial
impact footprint.

The resulting impact field is
\begin{equation}
    \mathcal E_t =
    \left\{
        \Delta V_i,\,
        \Delta V_i^m,\,
        \Delta\mathbf p_i;\,
        \mathcal C_t,\,
        \{W_{ip}\}
    \right\}_{i\in\Omega_c},
\label{eq:impact-field}
\end{equation}
where $\Omega_c$ is the set of receiving finite-volume cells. Each event also
retains its normal impact speed $v_{n,p}$ and equivalent diameter
$d_{\mathrm{eq},p}$ for evaluating retention and entrainment. Since every
incident particle represents milk, $\Delta V_p^m=\Delta V_p$.

\subsection{Surface hydrodynamic evolution}
\label{sec:surface-hydrodynamics}

The surface operator $\mathcal F_{\boldsymbol{\theta}_s}$ advances a thin visible
layer with a finite-volume model~\cite{leveque2002fvm,toro2001shallow}, while a
passive bulk ledger records penetrated material. The conservative surface state is
\begin{equation}
\begin{aligned}
    &U_s
    =
    \left[
        h_s,\,
        h_s u_s,\,
        h_s v_s,\,
        h_s c_s
    \right]^\top ,
    \\
    &\partial_t U_s
    +
    \nabla\!\cdot F_s(U_s)
    =
    S_s ,
\label{eq:fvm-state}
\end{aligned}
\end{equation}
where $h_s$ is the surface-layer depth, $(u_s,v_s)$ the depth-averaged tangential
velocity, and $c_s$ the milk volume fraction. The milk content $h_sc_s$ is advected
with the $h_s$ mass flux, avoiding a prescribed pattern velocity.

The depth-integrated pressure contribution per unit density is
\begin{gather}
    p_s
    =
    \tfrac{1}{2}g_s(t)h_s^2,
    \label{eq:fvm-pressure}\\
    g_s(t)
    =
    \alpha_s g_n(t),
    \label{eq:effective-surface-gravity}\\
    g_n(t)
    =
    -n_c^\top R_c^\top\!\left(g-\ddot o_c\right),
    \label{eq:normal-effective-gravity}
\end{gather}
Here, $n_c$ is the outward surface normal, $g_n(t)>0$ the inward effective
normal gravity at the cup-frame origin, and $\alpha_s$ the calibrated
hydrostatic scale; $h_su_s$ and $h_sv_s$ are the depth-integrated momenta.

The source combines incident impact, cup inertia, entrainment, and momentum drag:
\begin{equation}
            S_s = S_s^{\mathrm{imp}} + S_s^{\mathrm{cup}} + S_s^{\mathrm{ent}} + S_s^{\mathrm{drag}}.
\label{eq:fvm-source-decomposition}
\end{equation}

\paragraph{Impact response.}
For each event in $\mathcal E_t$, the fraction of incident milk retained in the
visible layer is
\begin{equation}
    \chi
    =
    \left[
        1+
        \left(
            \frac{v_n^2}
            {a_\chi d_{\mathrm{eq}}}
        \right)^\beta
    \right]^{-1},
\label{eq:surface-retention}
\end{equation}
where $v_n$ is the normal impact speed, $d_{\mathrm{eq}}$ the equivalent jet
diameter, $a_\chi$ an acceleration scale ($\mathrm{m}\,\mathrm{s}^{-2}$), and
$\beta$ a dimensionless transition exponent. Weak impacts favor surface retention
($\chi\!\to\!1$), whereas stronger impacts increase penetration into the bulk.
The incoming volume is partitioned as
\begin{equation}
    \Delta V_s
    =
    \chi\Delta V,
    \qquad
    \Delta V_b
    =
    (1-\chi)\Delta V .
\label{eq:impact-partition}
\end{equation}
Milk volume and tangential momentum are partitioned by the same fraction. For
cell $i$, the retained contribution enters the surface state through
\begin{equation}
    \int_{t_n}^{t_{n+1}}
    S_{s,i}^{\mathrm{imp}}(t)\,dt
    =
    \frac{1}{A_{s,i}}
    \begin{bmatrix}
        \Delta V_{s,i}\\
        \rho^{-1}\Delta\mathbf p_{s,\parallel,i}\\
        \Delta V_{s,i}^{m}
    \end{bmatrix}.
\label{eq:impact-state-increment}
\end{equation}
The complementary quantities enter the passive bulk ledger; retained volume
deepens the surface and drives milk redistribution.

\paragraph{Cup motion.}
For a surface cell centered at $r_i=(\xi_i,0,\zeta_i)$ with velocity
$\mathbf u_{s,i}=(u_{s,i},0,v_{s,i})$, measured cup motion induces the cup-frame
tangential acceleration
\begin{equation}
\begin{aligned}
a_{s,i,\parallel}^{c}
=
\Pi_{\xi\zeta}\Big[
&R_c^\top(g-\ddot o_c)
-\dot{\omega}_c\times r_i\\
&-\omega_c\times(\omega_c\times r_i)
-2\omega_c\times\mathbf u_{s,i}
\Big],
\end{aligned}
\label{eq:cup-grid-force}
\end{equation}
where $\Pi_{\xi\zeta}$ projects onto the cup tangent plane. The corresponding
source acts only on the depth-integrated tangential momentum:
\begin{equation}
    S_{s,i}^{\mathrm{cup}}
    =
    \left[
        0,\,
        h_{s,i}a_{s,i,\xi}^{c},\,
        h_{s,i}a_{s,i,\zeta}^{c},\,
        0
    \right]^\top .
\label{eq:cup-source}
\end{equation}

Equation~\eqref{eq:normal-effective-gravity} defines normal gravity at the cup
origin, whereas Eq.~\eqref{eq:cup-grid-force} retains spatially varying rotational
forcing.

\paragraph{Entrainment.}
Following the entrainment hypothesis~\cite{morton1956turbulent}, a penetrating
stream draws surrounding surface liquid into the bulk. For event $p$, the
unconstrained entrainment ratio is

\begin{equation}
    \varepsilon_p
    =
    \frac{4\kappa_e h_0}{d_{\mathrm{eq},p}}
    \left(1-\chi_p\right),
    \label{eq:ent_efficiency}
\end{equation}
where $h_0$ is the initial visible-layer depth, $\chi_p$ the retention fraction,
and $\kappa_e$ a dimensionless coefficient. As a volume ratio,
$\varepsilon_p$ need not be bounded by one. Distributing
$\varepsilon_p\Delta V_p$ with weights $W_{ip}$ yields the local demand
$\Delta V_i^{\mathrm{ent}}$. Since the surface solver maintains
$h_{s,i}\geq h_{\min}$, the admissible removed fraction is
\begin{equation}
    \eta_i
    =
    \min\!\left(
        \dfrac{\Delta V_i^{\mathrm{ent}}}
             {A_{s,i}\,h_{s,i}},\;
        1-\dfrac{h_{\min}}{h_{s,i}}
    \right),
    \label{eq:ent_fraction}
\end{equation}
which preserves $h_{\min}$ and guarantees $0\leq\eta_i<1$. The corresponding
time-integrated source is
\begin{equation}
    \int_{t_n}^{t_{n+1}}
    S_{s,i}^{\mathrm{ent}}(t)\,dt
    =
    -\eta_i U_{s,i}.
    \label{eq:ent_source}
\end{equation}
All components are removed proportionally and recorded in the passive bulk
ledger; the resulting thinning draws surface liquid toward the impact.

\paragraph{Momentum drag.}
Unresolved viscous and boundary losses use the linear momentum-drag closure
\begin{equation}
    S_s^{\mathrm{drag}}
    =
    [0,-\kappa_s h_s u_s,
    -\kappa_s h_s v_s,0]^\top ,
\label{eq:drag-source}
\end{equation}
where $\kappa_s$ ($\mathrm{s}^{-1}$) damps tangential momentum without changing
surface volume or milk content.

\subsection{Physics-guided parameter identification}
\label{sec:parameter-identification}

LatteSim identifies shared parameters from elementary interactions: the effective
viscosity $\mu$ controls 3D pouring, while $\boldsymbol{\theta}_s$ governs surface
retention, transport, entrainment, and dissipation:
\begin{equation}
    \boldsymbol{\theta}
    =
    \left(\mu,\boldsymbol{\theta}_s\right),
    \qquad
    \boldsymbol{\theta}_s
    =
    \left(a_\chi,\beta,\alpha_s,\kappa_s,\kappa_e\right).
\label{eq:surface-parameters}
\end{equation}

They are jointly identified from the observed pattern evolution by
\begin{gather}
    \hat{\boldsymbol{\theta}}
    =
    \operatorname*{arg\,min}_{\boldsymbol{\theta}}
    \sum_k w_k\,
    \mathcal L_{\mathrm{art}}
    \left(P_{t_k}^{\boldsymbol{\theta}},Y_{t_k}\right),
    \label{eq:joint-identification}\\
    \mathcal L_{\mathrm{art}}(P,Y)
    =
    \mathcal L_{\mathrm{wBCE}}(P,Y)
    +
    \mathcal L_{\mathrm{wIoU}}(P,Y).
    \label{eq:art-loss}
\end{gather}
Here, $Y_{t_k}$ is the observed pattern and
$P_{t_k}^{\boldsymbol{\theta}}=\mathcal R(U_{s,t_k})$ its prediction. Following
F$^3$Net~\citep{wei2020f3net}, weighted BCE
promotes local pixel agreement, while weighted IoU measures global overlap. The
parameters are shared across calibration sequences and fixed for novel actions;
see Appendix~\ref{app:calibration_implementation} for optimization details.

\section{Experiments}
\label{sec:experiment}

\subsection{Experimental setup}
\paragraph{Dataset.}
We collected a real-world dataset of latte-art demonstrations performed by an experienced artist. The dataset comprises three groups: (1) a calibration set of short, elementary interactions, including fixed-point pouring, straight-line pouring, oscillatory pouring, and single-push actions; (2) a disjoint test set of novel, long-horizon sequences producing Solid Heart, Stacked Tulip, Layered Heart, and Swan; and (3) four additional sequences for pouring-dynamics validation. Test sequences are excluded from calibration, and all parameters remain fixed during evaluation. Each sequence provides synchronized pitcher and cup poses in $\mathrm{SE}(3)$, together with RGB-D recordings from three views. Dataset composition and preprocessing details are provided in Appendix~\ref{app:data}.

\paragraph{Baselines.}
We compare LatteSim with two differentiable simulation frameworks: FluidLab~\cite{xian2023fluidlab}, which includes a 3D latte-art task, and $\Phi$Flow~\cite{holl2024bf}, a general-purpose fluid simulator. We evaluate two settings. In the full 3D setting, \emph{FluidLab (3D)} follows its original latte-art pipeline using measured pitcher trajectories. To isolate surface evolution, \emph{FluidLab (2D)} and \emph{$\Phi$Flow (2D)} receive the same incident milk flux predicted by LatteSim. All methods are calibrated on the same elementary interactions. Implementation and calibration details are provided in Appendix~\ref{app:baselines_evaluation}.

\paragraph{Evaluation metrics.}
Because the evolving pattern is frequently occluded during pouring, we evaluate final-pattern accuracy from unobstructed post-pour top-down images. We report S-measure~\cite{fan2017smeasure} ($S\uparrow$) for global structure, symmetric Boundary Chamfer Distance~\cite{borgefors1988chamfer} ($\mathrm{BCD}\downarrow$) for contour alignment, and SSIM~\cite{wang2004ssim} and PSNR (both $\uparrow$) for image fidelity. Metric definitions are provided in Appendix~\ref{app:metrics}.

\subsection{Predicting novel pouring actions}

\begin{figure*}[p]
    \centering
    \includegraphics[width=\textwidth,height=0.85\textheight,keepaspectratio]{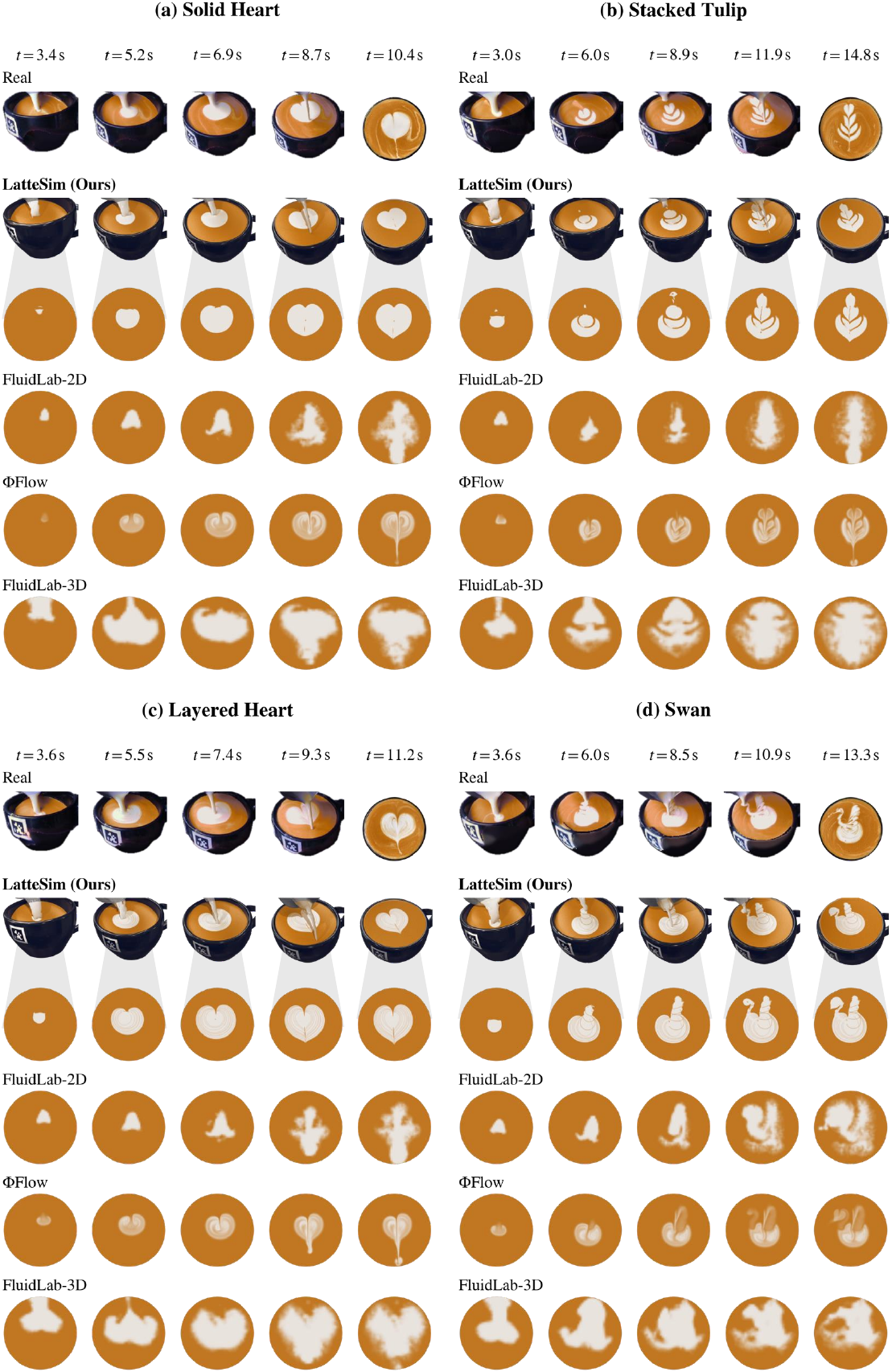}
    \caption{
    \textbf{Predicting the spatiotemporal evolution of latte-art patterns under novel, long-horizon pouring actions.}
    (a) Solid Heart.
    (b) Stacked Tulip.
    (c) Layered Heart.
    (d) Swan.
    Rows show five representative time steps for real observations,
    LatteSim scene and pattern renderings, FluidLab (2D),
    $\Phi$Flow (2D), and FluidLab (3D).
    The 2D baselines receive the same incident milk flux predicted by LatteSim,
    isolating receiving-side dynamics, whereas FluidLab (3D) performs
    end-to-end prediction from measured pitcher motion.
    LatteSim more faithfully preserves action-dependent deposition,
    transport, and deformation across all four patterns.
    }
    \label{fig:unseen_actions}
\end{figure*}

Figure~\ref{fig:unseen_actions} compares the temporal evolution of four unseen latte-art patterns, with quantitative evaluations of final-pattern accuracy reported in Table~\ref{tab:quantitative}. Additional temporal comparisons are provided in Appendix~\ref{app:complete_temporal_results}. Without recalibrating parameters for individual actions, LatteSim achieves an average SSIM of 0.757, outperforming the strongest baseline (0.675). Given the same predicted milk inflows, LatteSim more faithfully reproduces the observed pattern geometry and temporal evolution. In contrast, the 2D baselines struggle to capture surface transport and deformation, while FluidLab (3D) exhibits excessive spreading despite its volumetric representation. These results suggest that accurate prediction depends not merely on simulation dimensionality, but on physically consistent coupling of deposition, momentum transfer, and surface dynamics.

\begin{table*}[t]
    \centering
    \caption{\textbf{Quantitative comparison across four latte-art patterns: Solid Heart, Stacked Tulip, Layered Heart, and Swan.}}
    \label{tab:quantitative}

    \begingroup
    \setlength{\tabcolsep}{3.0pt}
    \renewcommand{\arraystretch}{1.12}
    \scriptsize

    \resizebox{\textwidth}{!}{%
    \begin{tabular}{@{}l*{16}{c}@{}}
        \toprule

        & \multicolumn{4}{c}{\textbf{Solid Heart}}
        & \multicolumn{4}{c}{\textbf{Stacked Tulip}}
        & \multicolumn{4}{c}{\textbf{Layered Heart}}
        & \multicolumn{4}{c}{\textbf{Swan}} \\

        \cmidrule(lr){2-5}
        \cmidrule(lr){6-9}
        \cmidrule(lr){10-13}
        \cmidrule(l){14-17}

        \textbf{Method}
        & S$\uparrow$ & BCD$\downarrow$ & SSIM$\uparrow$ & PSNR$\uparrow$
        & S$\uparrow$ & BCD$\downarrow$ & SSIM$\uparrow$ & PSNR$\uparrow$
        & S$\uparrow$ & BCD$\downarrow$ & SSIM$\uparrow$ & PSNR$\uparrow$
        & S$\uparrow$ & BCD$\downarrow$ & SSIM$\uparrow$ & PSNR$\uparrow$ \\
        \midrule

        FluidLab (2D)~\cite{xian2023fluidlab}
        & 0.644 & 4.97 & 0.547 & 18.42
        & 0.560 & 4.54 & 0.398 & 16.25
        & 0.561 & 5.14 & 0.486 & 17.15
        & 0.478 & 4.58 & 0.221 & 15.47 \\

        $\Phi$Flow (2D)~\cite{holl2024bf}
        & 0.785 & 2.94 & 0.777 & 22.19
        & 0.606 & 3.06 & 0.663 & 18.80
        & 0.620 & 5.72 & 0.652 & 18.82
        & 0.635 & \textbf{2.67} & 0.609 & 19.31 \\

        FluidLab (3D)~\cite{xian2023fluidlab}
        & 0.595 & 7.77 & 0.386 & 17.02
        & 0.384 & 11.59 & 0.110 & 13.19
        & 0.546 & 7.87 & 0.215 & 16.61
        & 0.505 & 5.43 & 0.293 & 15.74 \\

        \textbf{LatteSim (Ours)}
        & \textbf{0.878} & \textbf{2.21} & \textbf{0.875} & \textbf{23.03}
        & \textbf{0.750} & \textbf{1.78} & \textbf{0.763} & \textbf{19.71}
        & \textbf{0.798} & \textbf{3.20} & \textbf{0.710} & \textbf{22.02}
        & \textbf{0.748} & 3.52 & \textbf{0.679} & \textbf{20.59} \\

        \bottomrule
    \end{tabular}%
    }
    \endgroup
\end{table*}

\begin{figure}[t]
    \centering
    \includegraphics[width=0.9\textwidth]{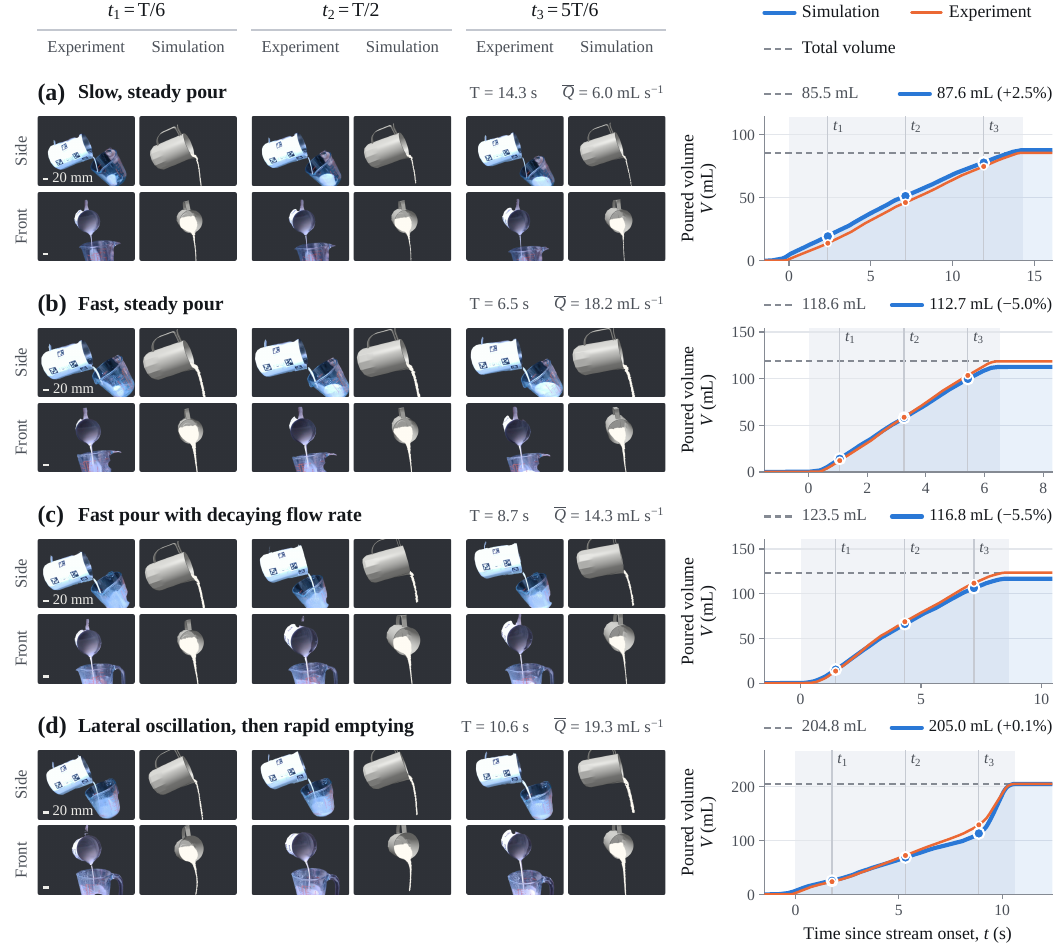}
    \caption{
    \textbf{Predicting transient milk discharge directly from measured pitcher motion.}
    Real and simulated pours are compared under
    (a) slow steady pouring,
    (b) fast steady pouring,
    (c) fast pouring with decaying flow, and
    (d) lateral oscillation followed by rapid emptying.
    \textbf{Left:} Experimental and simulated side and front views
    at three evenly spaced stages of each pour.
    \textbf{Right:} Predicted and experimental cumulative poured volume over time.
    LatteSim accurately captures both transient stream evolution and cumulative
    discharge across all four motions, achieving a mean absolute relative error
    of $3.3\%$ in final poured volume.
    }
    \label{fig:pouring_validation}
\end{figure}

\noindent\textbf{Pattern-specific comparisons.}
For \textbf{Solid Heart}, LatteSim captures continuous milk deposition and surface spreading, reproducing the gradual formation of a coherent heart shape, while the baselines exhibit irregular or excessive spreading. For \textbf{Stacked Tulip}, LatteSim preserves the distinct structures and spatial arrangement of successive deposits, whereas the baselines suffer from merging or distorted proportions. For \textbf{Layered Heart}, LatteSim maintains the curved layers formed by oscillatory pouring, while the baselines blur or distort their geometry. For \textbf{Swan}, LatteSim better reconstructs the body, neck, and head structures over a challenging long-horizon sequence. Although $\Phi$Flow (2D) achieves a lower BCD for Swan, LatteSim leads in S-measure, SSIM, and PSNR, indicating stronger structural and visual agreement.

\subsection{Pouring dynamics validation}
\label{sec:pouring_validation}

We evaluate whether LatteSim predicts action-conditioned milk discharge directly from measured pitcher motion, without prescribed flow-rate boundary conditions. Figure~\ref{fig:pouring_validation} compares simulation and experiment under four distinct conditions: slow steady pouring, fast steady pouring, fast pouring with decaying flow, and lateral oscillation followed by rapid emptying. For experimental reference, milk-stream widths measured from two camera views are used to estimate a relative flow-rate profile, whose integral is scaled by the separately weighed total volume; these measurements are not provided to the simulator. LatteSim reproduces the distinct temporal discharge behavior across all four conditions, including the rapid outflow during final emptying, while closely matching the cumulative poured volume. The final-volume errors are $+2.5\%$, $-5.0\%$, $-5.5\%$, and $+0.1\%$, with a mean absolute relative error of $3.3\%$. These results confirm that LatteSim derives transient inflow from pouring actions rather than relying on prescribed discharge profiles.

\subsection{Ablation study}
Ablations confirm the complementary roles of impact partitioning and surface evolution. Removing impact partitioning leaves all incident milk visible, producing oversized white regions; removing surface evolution prevents subsequent transport and deformation, leaving localized deposits. The full model performs best across all metrics.

\begin{table}[t]
    \centering
    \caption{Ablation results averaged over four novel patterns.}
    \label{tab:ablation}
    \begingroup
    \renewcommand{\arraystretch}{1.15}
    \small
    \begin{tabular}{@{}lcccc@{}}
        \toprule
        Method
        & S$\uparrow$
        & BCD$\downarrow$
        & SSIM$\uparrow$
        & PSNR$\uparrow$ \\
        \midrule
        w/o Impact Partitioning
        & 0.140 & 19.26 & 0.706 & 11.84 \\
        w/o Surface Evolution
        & 0.458 & 5.72 & 0.738 & 17.56 \\
        LatteSim (Full)
        & \textbf{0.794} & \textbf{2.68} & \textbf{0.757} & \textbf{21.34} \\
        \bottomrule
    \end{tabular}
    \endgroup
\end{table}

\section{Limitations}
\label{sec:limitations}
LatteSim focuses on the visible surface layer, while accounting for
penetrated liquid through a passive bulk ledger. This surface-oriented
formulation is well suited to capturing the dominant visual dynamics of
latte-art formation. Future work could add richer subsurface and
bulk-to-surface dynamics for more energetic, complex pouring regimes.

\section{Conclusion}
\label{sec:conclusion}
We present LatteSim, an action-conditioned differentiable fluid simulator
that predicts novel pouring outcomes from limited visual observations. It
combines physical expressiveness and visual calibratability while
generalizing to novel, long-horizon pours and outperforming leading baselines.
Experiments show these principles help models predict novel actions rather
than overfit observed dynamics.

\paragraph{LLM usage statement}
The authors used ChatGPT, developed by OpenAI, for language editing,
grammatical refinement, and improvements to the clarity and organization
of the manuscript. All research ideas, scientific concepts, research
methodologies, analyses, results, and conclusions were developed, reviewed,
and verified by the authors. The authors take full responsibility for the
accuracy, originality, reproducibility, and integrity of the submitted work.

{
    \small
    \bibliographystyle{ieeenat_fullname}
    \bibliography{main}
}

\clearpage
\begin{center}
    {\Large\bfseries A Latte of Physics: Predicting Latte Art from Novel Pouring Motions\par}
    \vspace{0.5em}
    {\large Supplementary Material\par}
\end{center}
\vspace{1em}
\appendix
\setcounter{figure}{0}
\setcounter{table}{0}
\setcounter{equation}{0}
\renewcommand{\thefigure}{S\arabic{figure}}
\renewcommand{\thetable}{S\arabic{table}}
\renewcommand{\theequation}{S\arabic{equation}}
\renewcommand{\theHfigure}{supplementary.\arabic{figure}}
\renewcommand{\theHtable}{supplementary.\arabic{table}}
\renewcommand{\theHequation}{supplementary.\arabic{equation}}

\begingroup
\noindent
\begin{minipage}{\textwidth}
\setlength{\parindent}{0pt}
\noindent{\large\bfseries Supplementary overview}\par
\vspace{7pt}
\begingroup
\raggedright
\fontsize{10}{13}\selectfont
This supplementary material provides implementation details and additional
experimental results for LatteSim. Appendices~A--D describe the physical
formulation, data acquisition and preprocessing, parameter identification,
baseline configurations, and evaluation protocol. Appendix~E presents extended
qualitative results through supplementary videos and temporal comparisons for
the four test patterns.
\par
\endgroup
\vspace{16pt}
\noindent{\large\bfseries Supplementary contents}\par
\vspace{10pt}
\begingroup
\hypersetup{linkcolor=black}
\setlength{\parindent}{0pt}
\setlength{\parskip}{0pt}
\newcommand{\suppcontentssection}[3]{%
    {\fontsize{10.5}{15}\selectfont\bfseries
    \noindent\hyperref[#1]{\makebox[2.2em][l]{#2}#3}%
    \nobreak\hfill\makebox[2.4em][r]{\pageref{#1}}\par}\vspace{4pt}}
\newcommand{\suppcontentssubsection}[3]{%
    {\fontsize{10}{15}\selectfont\normalfont
    \noindent\hspace*{1.5em}\hyperref[#1]{\makebox[2.8em][l]{#2}#3}%
    \nobreak\hfill\makebox[2.4em][r]{\pageref{#1}}\par}}
    \suppcontentssection{app:method}{A.}{Model formulation and implementation}
    \suppcontentssubsection{app:notation}{A.1}{Notation and operator interfaces}
    \suppcontentssubsection{app:pouring_details}{A.2}{Inertia-aware pouring dynamics}
    \suppcontentssubsection{app:transfer_details}{A.3}{Conservative flow-to-surface transfer}
    \suppcontentssubsection{app:surface_details}{A.4}{Surface hydrodynamic evolution}
    \suppcontentssubsection{app:rendering}{A.5}{Rendering}
    \vspace{13pt}
    \suppcontentssection{app:data}{B.}{Dataset and data preprocessing}
    \suppcontentssubsection{app:data_acquisition}{B.1}{Data acquisition and vessel setup}
    \suppcontentssubsection{app:dataset_composition}{B.2}{Dataset composition and split}
    \suppcontentssubsection{app:trajectory_preprocessing}{B.3}{Motion and pose reconstruction}
    \vspace{13pt}
    \suppcontentssection{app:calibration_implementation}{C.}{Parameter identification and reproducibility}
    \suppcontentssubsection{app:surface_calibration}{C.1}{Joint parameter identification}
    \suppcontentssubsection{app:numerical_configuration}{C.2}{Numerical configuration and runtime}
    \suppcontentssubsection{app:shared_parameters}{C.3}{Shared parameters and test-time protocol}
    \vspace{13pt}
    \suppcontentssection{app:baselines_evaluation}{D.}{Baselines and evaluation protocol}
    \suppcontentssubsection{app:comparison_protocol}{D.1}{Comparison scope and common protocol}
    \suppcontentssubsection{app:fluidlab_3d}{D.2}{FluidLab (3D)}
    \suppcontentssubsection{app:surface_baselines}{D.3}{Receiving-side baselines}
    \suppcontentssubsection{app:metrics}{D.4}{Evaluation protocol and metrics}
    \vspace{13pt}
    \suppcontentssection{app:additional_results}{E.}{Additional qualitative results}
    \suppcontentssubsection{app:supplementary_videos}{E.1}{Supplementary videos}
    \suppcontentssubsection{app:complete_temporal_results}{E.2}{Extended temporal comparisons}
\endgroup
\end{minipage}
\endgroup

\clearpage
\section{Model formulation and implementation}
\label{app:method}

LatteSim consists of three sequential modules: inertia-aware pouring dynamics
(Sec.~\ref{app:pouring_details}), conservative flow-to-surface transfer
(Sec.~\ref{app:transfer_details}), and surface hydrodynamic evolution
(Sec.~\ref{app:surface_details}). The simulated states are rendered as pattern maps
for calibration and quantitative evaluation, and as scene images for qualitative
comparison (Sec.~\ref{app:rendering}).

\subsection{Notation and operator interfaces}
\label{app:notation}

\paragraph{Coordinate frames and spatial mapping.}\mbox{}\\*[2pt]
\emph{Reference frames.} The world vertical is estimated from straight scene edges
(Sec.~\ref{app:trajectory_preprocessing}). The pouring simulation runs in the pitcher frame $\mathcal{P}$,
which is fixed to the pitcher CAD model.

\par\smallskip\noindent
\emph{Receiving surface.} The horizontal receiving surface is reconstructed from the cup pose, cup CAD geometry, and current simulated
liquid inventory. Its frame $\mathcal{S}(t)$ has its origin at the surface centre $\mathbf{c}(t)$ and its normal
$\mathbf{n}$ along the world vertical. Its horizontal axes remain aligned with the world axes, so it translates
with the surface centre without rotating with the cup.

\par\smallskip\noindent
\emph{Reference-disc mapping.} Let $a$ and $b$ denote the major and minor semi-axes of the receiving surface.
Its small ellipticity is neglected. The geometric-mean semi-axis, reference-disc radius, and aspect-ratio bound are
\begin{equation}
\begin{gathered}
\rho_{\mathcal{S}}(t)=\sqrt{ab},\qquad R=43.5\,\mathrm{mm},\\[2pt]
a/b\leq1.06.
\end{gathered}
\label{eq:supp_reference_disc_geometry}
\end{equation}
Impact positions are mapped to the reference disc by
\begin{equation}
\mathbf{y}=\frac{R}{\rho_{\mathcal{S}}(t)}\,(\mathbf{x}-\mathbf{c}(t))_{\parallel}.
\label{eq:supp_reference_disc_mapping}
\end{equation}
Here, the subscript $\parallel$ denotes horizontal projection. The surface operator uses these reference-disc
coordinates.

\paragraph{Module states and interfaces.}
The pouring module tracks each particle's position, velocity, mass, reference volume, volume ratio, velocity
gradient, and APIC matrix. Each particle generates an impact event when it first crosses the receiving surface
in the downward direction.

The transfer module passes each event's crossing time, position, velocity, total volume, milk volume, and
three-dimensional momentum to the surface module. Events are aggregated over time windows to compute the volume
flux, mean normal impact speed, equivalent stream diameter, and entry point.

\begin{samepage}
The surface module evolves the visible layer's depth, tangential velocity, and milk volume fraction, represented
by the conservative state defined below (using the notation of Eq.~\eqref{eq:fvm-state}):
\begin{gather}
\begin{gathered}
h=h_s,\qquad \phi=c_s,\\
\mathbf{u}=(u_s,v_s).
\end{gathered}
\label{eq:supp_state_notation}\\[2pt]
U_s=[h,h\mathbf{u}^{\mathsf T},h\phi]^{\mathsf T}.
\label{eq:supp_surface_state}
\end{gather}
\end{samepage}
A passive bulk ledger records the quantities transferred below the visible layer by penetration and entrainment,
without resolving the bulk hydrodynamics.

Initially, the milk in the pitcher is at rest, with its volume determined from the measured mass. The receiving
state consists initially of a stationary crema layer containing no visible milk, above a passive lower liquid
layer that is also at rest.

\paragraph{Time integration and module coupling.}
The pouring-dynamics module uses the material point method (MPM) to simulate milk motion within and downstream
of the moving pitcher. This simulation advances with a fixed time step, and each impact time is interpolated
within the step in which the particle crosses the receiving surface:
\begin{equation}
\Delta t_p=2\times10^{-5}\,\mathrm{s}.
\label{eq:supp_pouring_time_step}
\end{equation}

Impact events are aggregated over time windows to compute the impact descriptors. For coupling, events are also
binned into source-update intervals, each consisting of a surface half step, one update of all accumulated
sources, and a second surface half step:
\begin{equation}
\begin{aligned}
\Delta t_w&=\frac{1}{30}\,\mathrm{s},\\
\Delta t_e&=4\,\mathrm{ms}.
\end{aligned}
\label{eq:supp_coupling_intervals}
\end{equation}
Each surface half step is subdivided into CFL-limited substeps to satisfy the stability condition.

Simulation states are written at a fixed output frequency, while calibration and quantitative evaluation use
the final state:
\begin{equation}
f_{\mathrm{out}}=25\,\mathrm{Hz}.
\label{eq:supp_output_frequency}
\end{equation}

\paragraph{Notation summary.}
Table~\ref{tab:notation} summarizes the principal symbols, their SI units, and the shared values or ranges used
in the model.

\begin{table*}[t]
\centering
\caption{\textbf{Key notation and shared parameter values.} Fixed entries are shared across actions; ranges
describe variable quantities. Parentheses in the symbol column give the equivalent main-paper notation.
A dash in the unit column denotes a dimensionless quantity.}
\label{tab:notation}
\small
\setlength{\tabcolsep}{5pt}
\renewcommand{\arraystretch}{1.08}
\begin{tabularx}{\textwidth}{@{}p{0.12\textwidth}>{\raggedright\arraybackslash}Xp{0.13\textwidth}p{0.17\textwidth}@{}}
\toprule
Symbol & Definition & SI unit & Value / range \\
\midrule
\multicolumn{4}{@{}l}{\emph{Material and particle quantities}} \\
$g$ & Gravitational acceleration magnitude & m\,s$^{-2}$ & 9.81 \\
$\rho$ & Milk density & kg\,m$^{-3}$ & 930 \\
$\mu$ & Effective dynamic viscosity & Pa\,s & 0.01 \\
$K$ & Effective bulk modulus & Pa & $9\times10^5$ \\
$p_c$ & Tensile-pressure cutoff magnitude & Pa & 20 \\
$V_p$ & Reference volume per material point & m$^3$ & $1.953\times10^{-9}$ \\
$J$ & Particle volume ratio (current / reference) & -- & $>0$ \\
\addlinespace[4pt]
\multicolumn{4}{@{}l}{\emph{Reference geometry and time scales}} \\
$R$ & Reference-disc radius & m & 0.0435 \\
$a,\ b$ & Major and minor semi-axes of the receiving surface & m & $a\geq b>0$ \\
$\rho_{\mathcal S}$ & Geometric-mean semi-axis of the receiving surface & m & Variable \\
$\Delta t_p$ & Pouring-simulation time step (MPM) & s & $2\times10^{-5}$ \\
$\Delta t_w$ & Time window for impact descriptors & s & $1/30$ \\
$\Delta t_e$ & Source-update interval for module coupling & s & $4\times10^{-3}$ \\
$f_{\mathrm{out}}$ & Simulation output frequency & Hz & 25 \\
\addlinespace[4pt]
\multicolumn{4}{@{}l}{\emph{Impact and transfer quantities}} \\
$Q$ & Incident volume flow rate & m$^3$\,s$^{-1}$ & $\geq0$ \\
$v_n$ & Volume-weighted normal impact speed & m\,s$^{-1}$ & $\geq0$ \\
$d_{\mathrm{eq}}$ & Equivalent incident-stream diameter & m & $\geq0$ \\
$\chi$ & Fraction of incident milk retained in the visible layer & -- & $[0,1]$ \\
$a_\chi$ & Acceleration scale in the retention law & m\,s$^{-2}$ & 68.2 \\
$\beta$ & Transition exponent in the retention law & -- & 22.6 \\
$\varepsilon_e$ & Unconstrained entrained-to-incident volume ratio & -- & $\geq0$ \\
\addlinespace[4pt]
\multicolumn{4}{@{}l}{\emph{Surface variables and parameters}} \\
$h$ ($h_s$) & Visible-layer depth & m & $\geq0$ \\
$\mathbf{u}$ & Depth-averaged tangential velocity & m\,s$^{-1}$ & Variable \\
$\phi$ ($c_s$) & Milk volume fraction in the visible layer & -- & $[0,1]$ \\
$\alpha_s$ & Surface hydrostatic scaling factor & -- & 0.071 \\
$\kappa_s$ & Linear momentum-drag rate & s$^{-1}$ & 15.4 \\
$\kappa_e$ & Entrainment coefficient & -- & 0.038 \\
\bottomrule
\end{tabularx}
\end{table*}

\subsection{Inertia-aware pouring dynamics}
\label{app:pouring_details}

This section details the numerical implementation of the pouring-dynamics module introduced in
Sec.~\ref{sec:pouring-dynamics}.

\paragraph{Initialization and boundary conditions.}
The initial volume is $V_0=(m_0-252\,\mathrm{g})/(0.93\,\mathrm{g\,mL^{-1}})$, with $m_0$ the mass of pitcher and milk
weighed before the pour and 252\,g the tare. Points of volume $V_p$ (1.25\,mm spacing) fill the lattice sites inside the
cavity that have the lowest potential under the initial body-frame gravity, so that the milk starts with a level surface,
and rest for 1\,s before the recorded motion starts. A signed-distance field of the CAD model represents the pitcher;
its pouring lip is moved back by 6.1\,mm against the CAD tip to match the recordings. The wall is impermeable and
free-slip: grid nodes near the metal lose the velocity component into the wall, and points are kept at 0.5\,mm clearance.

\paragraph{Constitutive model and APIC-MPM updates.}
We use explicit, weakly compressible APIC-MPM with quadratic B-spline weights. The Kirchhoff stress is
\begin{equation}
\begin{aligned}
&\boldsymbol{\tau}=J\left(-p\mathbf{I}+2\mu\,\operatorname{dev}\mathbf{D}\right),\\
&p=K\left(J^{-1.1}-1\right),\\
&J\le\left(1-p_c/K\right)^{-1/1.1}.
\end{aligned}
\label{eq:supp_stress}
\end{equation}
where $\mathbf{D}$ is the symmetric velocity gradient and $J$ is updated by $\det(\mathbf{I}+\Delta t_p\mathbf{L})$,
with $\mathbf{L}$ the velocity gradient. The bound on $J$ lets the liquid carry 20\,Pa of tension; it is a cut-off of
the equation of state, with neither surface energy nor contact angle.

For particle--grid transfers, stencils are clipped at the metal and renormalized; the affine matrix is
reconstructed on the clipped stencil. The effective dynamic viscosity controls the viscous stress and is the
pouring module's only calibrated material parameter. Its reported value is $\mu=0.01$\,Pa\,s, shared across all
actions; its identification together with the surface parameters is described in
Sec.~\ref{app:surface_calibration}, following Eq.~\eqref{eq:joint-identification}.

\paragraph{Motion-induced forcing and spout sloshing.}
The grid is fixed in $\mathcal{P}$. With $\mathbf{R}_{\mathcal{P}}$ the pitcher orientation, $\mathbf{a}_o$ the world
acceleration of the pivot, $\mathbf{r}$ the position relative to it, and $\boldsymbol{\omega},\boldsymbol{\alpha}$ the
body-frame angular velocity and acceleration, every point receives the acceleration
\begin{equation}
\begin{split}
\mathbf{f}={}&\mathbf{R}_{\mathcal{P}}^{\top}(\mathbf{g}-\mathbf{a}_o)-\boldsymbol{\alpha}\times\mathbf{r}\\
&-\boldsymbol{\omega}\times(\boldsymbol{\omega}\times\mathbf{r})-2\,\boldsymbol{\omega}\times\mathbf{v}.
\end{split}
\label{eq:supp_inertial_force}
\end{equation}
The four terms account for gravity and pivot translation, Euler acceleration, centrifugal acceleration, and
Coriolis acceleration, respectively.
The derivatives are analytic derivatives of the pose splines, evaluated at the middle of each step.

Sloshing in the spout channel is represented by a reduced-order oscillator driven by the lateral component of the same
acceleration at the lip, $f_{\perp}$:
\begin{equation}
\ddot q+2\zeta\omega_0\dot q+\omega_0^2q=P f_{\perp},
\label{eq:supp_slosh}
\end{equation}
with $\omega_0/2\pi=4.8$\,Hz, $\zeta=0.07$, $P=0.45$. When a point leaves through the spout it receives, once, the
lateral displacement $q$ and velocity $\dot q$; liquid inside the pitcher is not affected.

\paragraph{Time integration and discharge tracking.}
Time integration uses symplectic Euler; $\Delta t_p$ is 93\,\% of the acoustic limit
$0.28\,\Delta x/\sqrt{1.1K/\rho}$. After leaving the spout, material points remain on the MPM grid and continue
to evolve under the full dynamics. Their first downward crossing of the liquid plane in the cup generates the
transfer events; the points are then removed and their crossing quantities recorded, as detailed in
Sec.~\ref{app:transfer_details}.

\paragraph{Pouring-dynamics validation.}
Table~\ref{tab:discharge} compares the discharged volume with the weighings for the four evaluated patterns.
Their mean error is $-2.11$\,\% and the rms error is 3.29\,\% (5.30\,mL).

\begin{table}[t]
\centering
\caption{\textbf{Discharge comparison for the four test patterns.}\newline Simulated volumes precede the rescaling in
Sec.~\ref{app:transfer_details}.}
\label{tab:discharge}
\footnotesize
\setlength{\tabcolsep}{2.5pt}
\renewcommand{\arraystretch}{1.15}
\begin{tabular*}{\columnwidth}{@{\extracolsep{\fill}}ccccc@{}}
\toprule
Pattern & Initial (mL) & Measured (mL) & Simulated (mL) & Error (\%) \\
\midrule
Solid Heart   & 183.44 & 162.80 & 163.32 & $+0.32$ \\
Stacked Tulip & 166.56 & 140.75 & 140.41 & $-0.24$ \\
Layered Heart & 188.06 & 161.61 & 151.73 & $-6.11$ \\
Swan          & 183.23 & 158.28 & 154.47 & $-2.41$ \\
\bottomrule
\end{tabular*}
\end{table}

\subsection{Conservative flow-to-surface transfer}
\label{app:transfer_details}

\begingroup
\clubpenalty=10000
\widowpenalty=10000
\brokenpenalty=10000

The transfer operator converts particle crossings into an impact field on the receiving grid, connecting the
pouring simulation to the surface model.

\paragraph{Receiving surface and impact kinematics.}
The receiving plane is reconstructed from the cup geometry and current simulated liquid inventory, using the
frame defined in Sec.~\ref{app:notation}. It is kept at least 2.5\,mm below the spout tip.
Impact velocities are expressed relative to the horizontal motion of the surface centre; cup rotation and the
rise of the simulated surface are not subtracted. The normal impact speed is therefore the downward world
velocity at the crossing.

\paragraph{First-crossing event construction.}
Let $s$ denote the signed height of a released particle above the receiving plane.
A downward crossing is detected and interpolated within the MPM step as
\begin{equation}
\begin{gathered}
s_k>0,\qquad s_{k+1}\leq0,\\[2pt]
\theta=\frac{s_k}{s_k-s_{k+1}},\\
t^\ast=t_k+\theta\,\Delta t_p,\\
\mathbf{x}^\ast=\mathbf{x}_k
  +\theta\bigl(\mathbf{x}_{k+1}-\mathbf{x}_k\bigr).
\end{gathered}
\label{eq:crossing_interpolation}
\end{equation}
The event uses the velocity at the end of the step. Each particle is removed at its first crossing, so it
generates only one event.

\paragraph{Event quantities and volume normalization.}
Each event carries total volume, milk volume, and three-dimensional momentum relative to the surface centre:
\begin{equation}
\begin{gathered}
\mathbf{e}_e=\bigl[V_e,\,V_e^m,\,\mathbf{p}_e\bigr]^{\mathsf T},\\
V_e^m=V_e.
\end{gathered}
\label{eq:supp_event_quantities}
\end{equation}
The volume equality follows because each incident particle represents milk; the tangential momentum component
enters the surface model. Before deposition, event volumes are multiplied by the ratio of the sequence's
weighed discharge to its simulated discharge.

\begin{samepage}
\paragraph{Windowed impact descriptors.}
Events are aggregated over the descriptor windows defined in Sec.~\ref{app:notation}.
With $v_{n,e}$ denoting an event's normal impact speed, the volume flow rate, volume-weighted normal speed,
equivalent stream diameter, and Froude number are
\begin{equation}
\begin{gathered}
Q=\frac{1}{\Delta t_w}\sum_e V_e,
\qquad
v_n=\frac{\sum_e V_e v_{n,e}}{\sum_e V_e},\\[2pt]
d_{\mathrm{eq}}=\sqrt{\frac{4Q}{\pi v_n}},
\qquad
\mathrm{Fr}^2=\frac{v_n^2}{g\,d_{\mathrm{eq}}}.
\end{gathered}
\label{eq:supp_descriptors}
\end{equation}
\end{samepage}

\paragraph{Conservative spatial deposition.}
Each event is distributed to receiving cells using normalized quadratic tensor-product B-spline weights:
\begin{equation}
w_{e,i}=\frac{\gamma_iK_h(\mathbf{y}_i-\mathbf{y}_e)}
{\sum_{j\in\mathcal{D}}\gamma_jK_h(\mathbf{y}_j-\mathbf{y}_e)}.
\label{eq:normalized_deposition_weights}
\end{equation}
Here, $\gamma_i$ is the open-area fraction of a cell and $\mathcal D$ contains the cells in the cup.
The kernel bandwidth is 1.25\,mm, with a half-support of 1.875\,mm; the subscript $h$ in $K_h$ denotes this
bandwidth rather than the visible-layer depth. The subsequent partition between the visible layer and bulk is
described in Sec.~\ref{app:surface_details}.

\paragraph{Conservation and spill accounting.}
Conservation is evaluated for the event quantities supplied to deposition.
Events with no valid receiving cells within the kernel support are classified as spill and excluded from deposition.
Let $\mathcal A$ denote the accepted events and $\mathbf e_{\mathrm{spill}}$ the total spilled quantities.
Normalized weights then give
\begin{equation}
\begin{gathered}
\displaystyle
\sum_{i\in\mathcal D}w_{e,i}=1
\qquad(e\in\mathcal A),\\[3pt]
\displaystyle
\sum_{i\in\mathcal D}\sum_{e\in\mathcal A}
w_{e,i}\mathbf e_e
=\sum_{e\in\mathcal A}\mathbf e_e,\\[3pt]
\displaystyle
\sum_{e\in\mathcal A}\mathbf e_e
=\sum_e\mathbf e_e-\mathbf e_{\mathrm{spill}}.
\end{gathered}
\label{eq:supp_conservation}
\end{equation}
Thus the handoff conserves accepted total volume, milk volume, and momentum, while accounting for spill
separately. Across all tested sequences, the normalized kernel deposits 100.00\,\% of each
accepted extensive quantity.

\par\endgroup

\subsection{Surface hydrodynamic evolution}
\label{app:surface_details}

The surface model combines retained deposition, entrainment, cup-motion forcing, and momentum drag to evolve the
visible pattern.

\begingroup
\clubpenalty=10000
\widowpenalty=10000
\brokenpenalty=10000

\paragraph{Surface representation and governing equations.}
The visible layer is represented as a thin sheet of crema and foam above the lower liquid.
Its state follows the notation in Sec.~\ref{app:notation}, and its five shared parameters are listed in
Tab.~\ref{tab:notation}; no action-specific surface parameter is introduced.
The depth, tangential momentum, and milk content obey
\begin{equation}
\begin{gathered}
\partial_th+\nabla\!\cdot(h\mathbf{u})=S_h,\\
\partial_t(h\mathbf{u})
  +\nabla\!\cdot\!\left(h\mathbf{u}\mathbf{u}
  +\tfrac12g_sh^2\mathbf{I}\right)=\mathbf{S}_u,\\
\partial_t(h\phi)+\nabla\!\cdot(h\phi\mathbf{u})=S_\phi.
\end{gathered}
\label{eq:supp_surface_system}
\end{equation}
Here, $S_h$ and $S_\phi$ collect the depth and milk-content changes from retained deposition and entrainment.
Consistent with Eq.~\eqref{eq:fvm-source-decomposition}, the momentum source is
\begin{equation}
\begin{gathered}
\mathbf{S}_u=-\kappa_s h\mathbf{u}+\mathbf{S}_u^{\mathrm{imp}}\\
{}+\mathbf{S}_u^{\mathrm{ent}}+h\mathbf{a}_{\parallel}^{c}.
\end{gathered}
\label{eq:supp_surface_momentum_source}
\end{equation}
The impact and entrainment terms add retained tangential momentum and remove momentum with the entrained
liquid, respectively; cup forcing and drag act on momentum.

\paragraph{Impact retention and bulk partition.}
The fraction of incident milk retained in the visible layer is
\begin{equation}
\begin{gathered}
\chi=\left[1+\left(\frac{v_n^2}{a_\chi d_{\mathrm{eq}}}\right)^{\beta}\right]^{-1},\\
a_\chi=g\,\mathrm{Fr}_c^2.
\end{gathered}
\label{eq:supp_chi}
\end{equation}
The critical Froude number is 2.637, giving a retention scale of 68.2\,m\,s$^{-2}$ as listed in
Tab.~\ref{tab:notation}.
The partition is applied once per source step after event accumulation.
The retained fraction of volume, milk volume, and tangential momentum enters the visible layer through the
normalized kernel of Eq.~\eqref{eq:normalized_deposition_weights}.
The complementary fraction of volume, milk volume, and momentum enters the passive bulk ledger, whose
hydrodynamics are not resolved.

\paragraph{Entrainment and admissible removal.}
Following the entrainment hypothesis~\cite{morton1956turbulent}, a penetrating stream draws surrounding
surface liquid into the bulk.
The unconstrained entrainment ratio and initial visible-layer depth are
\begin{equation}
\begin{gathered}
\varepsilon_e=\frac{4\kappa_e h_0}{d_{\mathrm{eq},e}}\left(1-\chi_e\right),\\
h_0=4\,\mathrm{mm}.
\end{gathered}
\label{eq:supp_entrainment}
\end{equation}
The coefficient $\kappa_e$ is dimensionless, and the volume ratio $\varepsilon_e$ can exceed one.
The requested entrained volume is distributed with the same normalized weights used for deposition:
\begin{equation}
\Delta V_i^{\mathrm{ent}}=\sum_e w_{e,i}\varepsilon_eV_e.
\label{eq:supp_entrainment_demand}
\end{equation}
The actual removed fraction is limited by the available layer depth:
\begin{equation}
\begin{gathered}
\eta_i=\min\!\left(
  \frac{\Delta V_i^{\mathrm{ent}}}{A_i h_i},\
  1-\frac{h_{\min}}{h_i}
\right),\\
h_{\min}=0.2\,\mathrm{mm}.
\end{gathered}
\label{eq:positive_entrainment_limiter}
\end{equation}
All components of the conservative state are removed proportionally and recorded in the passive bulk ledger,
as in Eq.~\eqref{eq:ent_source}.

\paragraph{Cup-motion forcing and momentum drag.}
Cup motion affects both the hydrostatic pressure and the tangential momentum.
The inward effective normal gravity at the cup-frame origin and its surface scaling are
\begin{equation}
\begin{gathered}
g_n(t)=-\mathbf{n}_c^{\mathsf T}\mathbf{R}_c^{\mathsf T}
  \bigl(\mathbf{g}-\ddot{\mathbf{o}}_c\bigr),\\
g_s(t)=\alpha_s g_n(t).
\end{gathered}
\label{eq:supp_surface_gravity}
\end{equation}
For a stationary cup, the scaled gravity is 0.70\,m\,s$^{-2}$.
The tangential acceleration follows Eq.~\eqref{eq:cup-grid-force}, including the spatially varying rotational
terms.
Linear drag damps tangential momentum at the shared rate $\kappa_s$, without changing layer depth or milk
content, as in Eq.~\eqref{eq:drag-source}.

\paragraph{Spatial discretization and cup boundary.}
The cup is represented by a disc of cut cells; cells with an open-area fraction below 0.5 are merged.
The wall passes no mass, its pressure term is closed exactly, and it exerts no friction.
Depth and momentum use a first-order Rusanov flux.
Milk fraction transport uses a least-squares MUSCL reconstruction with a min--max limiter and a bounded
flux-corrected antidiffusive step; milk content is transported with the depth flux, consistent with
Eq.~\eqref{eq:fvm-state}.

\paragraph{Time integration and stability.}
Time integration uses two-stage SSP Runge--Kutta with a CFL number of 0.8 and a maximum substep of 2\,ms.
With $A_i$ and $P_i$ denoting cell area and perimeter, the CFL-limited step and the applied cap are
\begin{equation}
\begin{aligned}
\Delta t_{\mathrm{CFL}}&=
0.8\,\frac{\min_i(A_i/P_i)}
{\max(\lVert\mathbf{u}\rVert_\infty+\sqrt{g_sh})},\\
\Delta t&=\min(\Delta t_{\mathrm{CFL}},\,2\,\mathrm{ms}).
\end{aligned}
\label{eq:supp_surface_time_step}
\end{equation}
Each source interval advances the surface by a half step with cup forcing and drag, then evaluates the impact
descriptors. Retained volume, milk volume, and momentum are deposited, entrainment is applied, and the second
surface half step completes the interval.
Flux correction bounds the milk content, and a numerical depth guard maintains positivity:
\begin{equation}
\begin{gathered}
0\leq h\phi\leq h,\\
h_{\mathrm{guard}}=10^{-10}\,\mathrm{m}.
\end{gathered}
\label{eq:supp_surface_admissibility}
\end{equation}
This numerical guard is distinct from the minimum depth used to limit entrainment in
Eq.~\eqref{eq:positive_entrainment_limiter}.

\par\endgroup

\subsection{Rendering}
\label{app:rendering}

\paragraph{Pattern-map rendering.}
The visible crema-film thickness is $f=h(1-\phi)$, and the surface state is converted into the scalar pattern map
\begin{equation}
P=\mathrm{clip}\!\left(\frac{H_f-f}{H_f/2},0,1\right)
  \mathrm{clip}\!\left(\frac{h\phi}{h_f},0,1\right).
\label{eq:supp_pattern_render}
\end{equation}
The first clipped factor increases as the crema film thins, whereas the second suppresses milk appearance when
$h\phi$ is small; the reference scales are $H_f=1.697$\,mm and $h_f=0.5$\,mm.
The map is sampled on $512^2$ pixels over $\pm1.05R$ and smoothed with a Gaussian of $\sigma=0.5$\,mm.
It enters calibration and quantitative evaluation and is shown in the third rows of
Figs.~\ref{fig:temporal_solid_heart}--\ref{fig:temporal_swan}.

\paragraph{Scene rendering.}
Scene renders support visual comparison only and enter neither calibration nor quantitative evaluation.
They are path traced in Blender~5.2 (Cycles) using the calibrated experimental cameras.
The pitcher uses the lip-corrected CAD model, while the cup is built from its reconstructed outer profile with an
assumed 6\,mm wall; both retain their tag stickers.
The stream is extracted as the 0.5 iso-surface of the material-point volume fraction on a 0.5\,mm grid and accumulated
over a 16\,ms exposure, while the liquid surface is textured with the pattern map.
The depth-camera colour response is imitated, and the recorded and rendered crema and foam share a common palette in
the second rows of Figs.~\ref{fig:temporal_solid_heart}--\ref{fig:temporal_swan}.

\section{Dataset and data preprocessing}
\label{app:data}

\subsection{Data acquisition and vessel setup}
\label{app:data_acquisition}

\paragraph{Acquisition setup.}
Three RGB-D cameras (Intel RealSense D400 series) record colour and depth at $848\times480$ pixels.
Although configured at 30\,fps, they store 11--15 frames per second per camera.
Two phones record $1920\times1080$ video at 30\,fps, one from an oblique view and the other from a steep overhead view.
For each latte-art recording, the finished cup is additionally photographed from above at $3024\times4032$ pixels.
AprilTags of family 36h11 are attached to the pitcher (four tags) and cup (two tags).

\begin{figure*}[t]
\centering
\includegraphics[width=\textwidth]{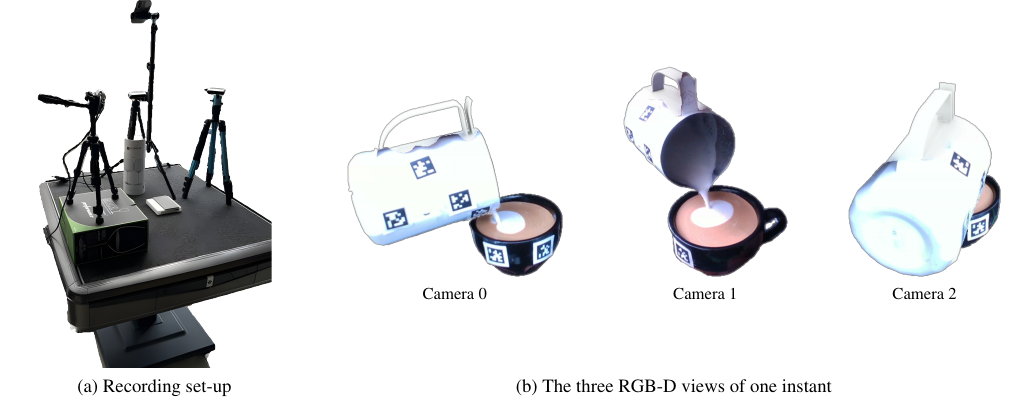}
\caption{\textbf{Acquisition setup.} (a) Recording set-up with three RGB-D cameras and two phones around the
pouring table. (b) The three synchronized RGB-D views at one instant. Background removed for clarity.}
\label{fig:acquisition_setup}
\end{figure*}

\paragraph{Vessel geometry and initial conditions.}
The cup model is reconstructed from its outer silhouette, with a rim diameter of 100.4\,mm and a height of 60.1\,mm.
Its interior assumes a 6\,mm wall, giving an inner rim diameter of 88.4\,mm.
The measured quantities are the combined mass of pitcher and milk before and after each pour, using a pitcher tare of
252\,g and a milk density of 0.93\,g\,mL$^{-1}$.
The initial state assumes milk at rest at $t=0$ beneath a uniform 4\,mm crema layer with no visible milk.

\begin{figure}[t]
\centering
\includegraphics[width=0.45\linewidth]{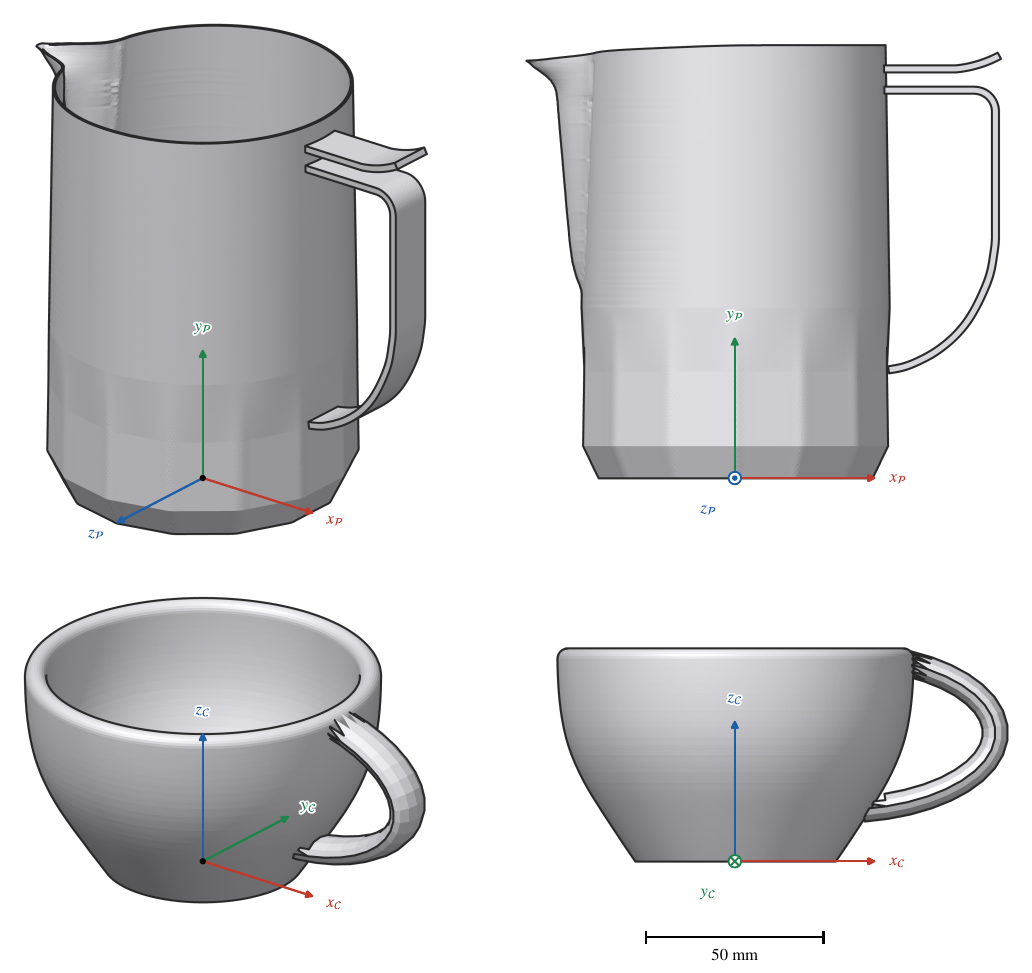}
\caption{\textbf{Vessel models.} Orthographic views of the pitcher (top) and cup (bottom) at a common scale,
with the axes of the pitcher frame $\mathcal{P}$ and the cup frame $\mathcal{C}$ (arrows of 40\,mm from the origins).}
\label{fig:cad_models}
\end{figure}

\paragraph{Recording protocol and synchronization.}
Each recording contains a mixing pour, a weighing, and a latte-art pour; throughout this supplement, a sequence refers
to the latte-art pour.
The RGB-D frames are time-stamped on receipt using one host clock but are not hardware synchronized, leaving
15--40\,ms offsets between cameras.
Each camera is therefore evaluated at its own image time.
The temporal offset of each phone is estimated by correlating the pitcher speed from its tag track with the
reconstructed trajectory, giving correlations of 0.72--0.85.

\subsection{Dataset composition and split}
\label{app:dataset_composition}

\paragraph{Dataset organization.}
Table~\ref{tab:dataset_organization} groups the recordings by action or pattern, observation type, and experimental use.
Following Sec.~\ref{sec:experiment}, the elementary calibration actions are fixed-point pouring, straight-line
pouring, oscillatory pouring, and a single push.
The oscillatory calibration action contains one oscillation.

\begin{table*}[t]
\centering
\caption{\textbf{Dataset organization and experimental roles.} Recordings used for parameter identification are
separated from the pouring-validation and latte-art evaluation sets.}
\label{tab:dataset_organization}
\footnotesize
\setlength{\tabcolsep}{6pt}
\renewcommand{\arraystretch}{1.14}
\begin{tabularx}{\textwidth}{@{}
  >{\raggedright\arraybackslash}p{0.24\textwidth}
  >{\hsize=1.08\hsize\raggedright\arraybackslash}X
  >{\hsize=0.92\hsize\raggedright\arraybackslash}X@{}}
\toprule
\textbf{Dataset subset and role} & \textbf{Action or pattern} & \textbf{Primary observation} \\
\midrule
\multirow{4}{0.24\textwidth}{\textbf{Calibration}\\[-1pt]\emph{Parameter identification}}
 & Fixed-point pouring & final top-view pattern \\
 & Straight-line pouring & final top-view pattern \\
 & Oscillatory pouring & final top-view pattern \\
 & Single-push action & final top-view pattern \\
\arrayrulecolor{black!28}\cdashline{1-3}[0.4pt/1.6pt]\arrayrulecolor{black}
\multirow{4}{0.24\textwidth}{\textbf{Pouring validation}\\[-1pt]\emph{Pouring-dynamics evaluation}}
 & Slow steady pouring & stream profile and cumulative discharge \\
 & Fast steady pouring & stream profile and cumulative discharge \\
 & Fast pouring with decaying flow & stream profile and cumulative discharge \\
 & Lateral oscillation followed by rapid emptying & stream profile and cumulative discharge \\
\arrayrulecolor{black!28}\cdashline{1-3}[0.4pt/1.6pt]\arrayrulecolor{black}
\multirow{4}{0.24\textwidth}{\textbf{Latte-art test}\\[-1pt]\emph{Latte-art evaluation}}
 & Solid Heart & final top-view photograph \\
 & Stacked Tulip & final top-view photograph \\
 & Layered Heart & final top-view photograph \\
 & Swan & final top-view photograph \\
\bottomrule
\end{tabularx}
\end{table*}
\paragraph{Calibration and evaluation split.}
The unit of the split is one recorded pour.
Following Eq.~\eqref{eq:joint-identification}, the shared parameters
$\boldsymbol{\theta}=(\mu,\boldsymbol{\theta}_s)$ are identified from the elementary pattern observations in
Table~\ref{tab:dataset_organization}, whose final frames provide the targets described in
Sec.~\ref{app:surface_calibration}.
The rendering constants are fixed at the values in Sec.~\ref{app:rendering}.
The pouring-validation and latte-art test sets are reserved for evaluation.
All four latte-art test patterns share the model parameters, vessel models, and numerical configuration; only the
measured inputs in Table~\ref{tab:test_time_information} change between sequences.
The baseline configurations are described in Sec.~\ref{app:baselines_evaluation}.

\subsection{Motion and pose reconstruction}
\label{app:trajectory_preprocessing}

\paragraph{Camera and world-frame calibration.}
Camera intrinsics use the factory values, while the extrinsics are estimated from one ChArUco view per camera with a
reprojection error below 0.5 pixels.
The world vertical is estimated from straight scene edges and agrees with the reference direction within
0.01$^\circ$.

\paragraph{Vessel pose and trajectory reconstruction.}
For the calibration sequences, pitcher and cup poses are fitted to SAM~3 silhouettes in the three views using
differentiable CAD rendering with a Dice-based objective and temporal smoothness, then refined using the tag corners.
For the latte-art recordings, the pitcher is tracked by multi-view PnP on a bundle-adjusted tag rigid body, supplemented
by SAM~3 silhouettes in fast frames, while the cup is reconstructed from silhouettes and tag corners.
A constant rigid transform, estimated from the trajectories of three latte-art recordings without using the observed
patterns, expresses these pitcher poses in the registration of the calibration sequences.
The simulation trajectory is a cubic B-spline fitted through tag corners from the three cameras, with knots every
0.07\,s and samples at 60\,Hz.
One rigid transform per sequence registers this spline to the CAD trajectory, with rotational corrections of
2.3--3.6$^\circ$.
Outside the tag-measured interval, the 30\,Hz trajectory is used after smoothing over 0.23\,s.
A synthetic final turn to the upright pose is appended to the spline and overlaps the simulated interval by at most
0.42\,s.

\paragraph{Reprojection consistency.}
The projected cup agrees with its SAM~3 silhouette within 0--4 pixels in two views.
In one checked frame, tags rendered from the reconstructed poses lie within 1.7 pixels of the detected tag locations.
Because the silhouettes and tags also enter the pose fit, these measurements demonstrate reprojection consistency
rather than an independent estimate of pose accuracy.

\section{\texorpdfstring{Parameter identification and\\reproducibility}%
{Parameter identification and reproducibility}}
\label{app:calibration_implementation}

\subsection{Joint parameter identification}
\label{app:surface_calibration}

\paragraph{Calibration targets and objective.}
The shared parameter vector is $\boldsymbol{\theta}=(\mu,\boldsymbol{\theta}_s)$, with
$\boldsymbol{\theta}_s=(a_\chi,\beta,\alpha_s,\kappa_s,\kappa_e)$, as in Eq.~\eqref{eq:surface-parameters}.
Let $Y_k$ be the final observed milk mask for elementary action $k$, and
$P_k(\boldsymbol{\theta})=\mathcal R(U_{s,T_k}^{\boldsymbol{\theta}})$ the predicted map at its final time $T_k$.
These final frames are the observation times $t_k$ used here in Eq.~\eqref{eq:joint-identification}. The joint
pattern objective is
\begin{equation}
\begin{aligned}
\mathcal{L}(\boldsymbol{\theta})
&=\sum_k \mathcal{L}_{\mathrm{art}}
\bigl(P_k(\boldsymbol{\theta}),Y_k\bigr),\\
\mathcal{L}_{\mathrm{art}}(P,Y)
&=\mathcal{L}_{\mathrm{wBCE}}(P,Y)
+\mathcal{L}_{\mathrm{wIoU}}(P,Y).
\end{aligned}
\label{eq:supp_surface_loss}
\end{equation}
The pixel weight is $1+5\lvert\bar Y_k-Y_k\rvert$, with $\bar Y_k$ the mean of the target over a window of $31/352$
of the map width, inside $0.9R$ and the observed region. The sum uses the four elementary calibration actions;
discharge and stream shape do not enter this pattern loss. The weighted IoU term is used only for parameter
identification and is not reported as an evaluation metric. All parameters are shared across actions and fixed for
evaluation.

\paragraph{Differentiable surface rollout.}
The following reverse-pass and optimizer details concern the surface-parameter block of the joint objective, on a
$512^2$ surface grid. The rendering constants are held fixed at the values in Sec.~\ref{app:rendering}.
For fixed $\mu$, the impact events depend on the pouring simulation but not on $\boldsymbol{\theta}_s$, so they can
be reused across surface-parameter updates. Their dependence on $\mu$ remains part of
$P_k(\boldsymbol{\theta})$; the same cached events cannot represent a change in $\mu$.
For given $\mu$ and $\boldsymbol{\theta}_s$, transfer, surface evolution and pattern rendering are rolled out from the
initial state to the final frame. The partial gradient $\partial\mathcal{L}/\partial\boldsymbol{\theta}_s$ is obtained
by back-propagation through the unrolled steps of
Eqs.~\eqref{eq:supp_chi}, \eqref{eq:supp_entrainment}, \eqref{eq:supp_surface_system} and
\eqref{eq:supp_pattern_render}, summed over the
sequences.

\paragraph{Checkpointed reverse pass.}
The surface model is implemented a second time in PyTorch in double precision; its objective agrees with that of the
simulator to $10^{-8}$ on all four sequences. A forward pass records the discrete decisions of the solver (number of
sub-steps and state of the pour) and stores the state every 16 source steps. The reverse
pass recomputes each of these segments from its stored state and differentiates one source step at a time, so that
only one step is held in memory; the recorded decisions are constants of the gradient. Clips are differentiated as
implemented, with zero gradient where active. Quotients of the slope limiter whose denominator, a difference
of milk fractions, is below $10^{-6}$ are treated as constants; in one of the 96 reverse passes this threshold gave a
non-finite gradient and $10^{-4}$ was used. The gradient agrees with finite differences of the whole simulation to two
to three digits.

\begin{figure}[t]
\centering
\includegraphics[width=0.6\linewidth]{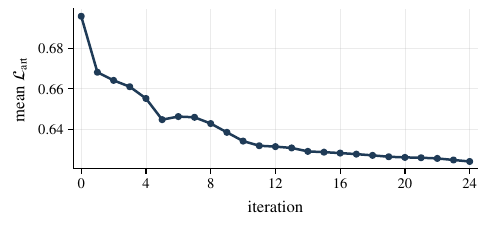}
\caption{\textbf{Surface-block calibration objective.} Mean $\mathcal{L}_{\mathrm{art}}$ over the four calibration
sequences against the iteration of the surface-parameter optimization ($512^2$ grid).}
\label{fig:calibration_loss}
\end{figure}

\paragraph{Optimization and gradient verification.}
We use Adam on $\log\theta_s$ with $\beta_1=0.9$, $\beta_2=0.999$, $\epsilon=0.05$ and a step
size of 0.04 that decays to 0.01 along a cosine schedule, for 24 iterations, starting from the values used during
model development; the gradient is that of the mean of $\mathcal{L}_{\mathrm{art}}$ over the four sequences. One
iteration takes about 13\,min. The mean $\mathcal{L}_{\mathrm{art}}$ falls from 0.696 to 0.624
(Fig.~\ref{fig:calibration_loss}), decreasing in every iteration but one; the reported $\theta_s$ is the last iterate
of this surface-block trace. These iteration counts and loss values describe the surface-block optimization.
Table~\ref{tab:notation} gives the reported values. Relative to initialization, the reduced gravity rises by 39\,\%, the
drag falls by 25\,\%, the entrainment coefficient rises by 16\,\%, and the two retention parameters change by less
than 10\,\%.

\begin{figure}[t]
\centering
\includegraphics[width=0.65\linewidth]{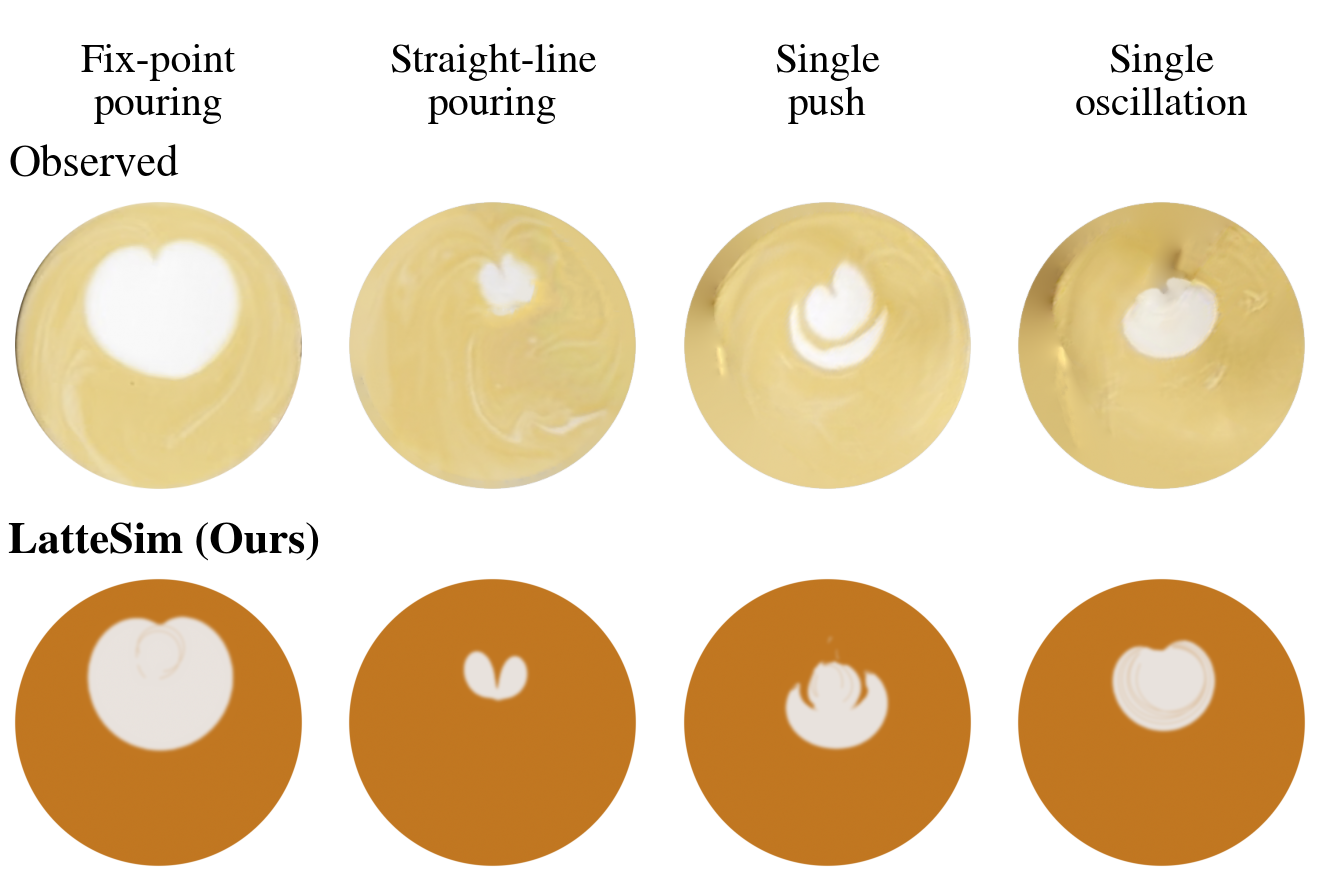}
\caption{\textbf{Final-frame results for the calibration sequences.} Final
observations (top; in their recorded colours) and LatteSim visible-milk maps at
$512^2$ (bottom) for fixed-point pouring, straight-line pouring, a single-push
action, and oscillatory pouring, from left to right. The displayed observations
exclude the pitcher and milk stream. These final frames are the targets used for
parameter identification.}
\label{fig:calibration_results}
\end{figure}

\begin{figure*}[t]
\centering
\includegraphics[width=\textwidth]{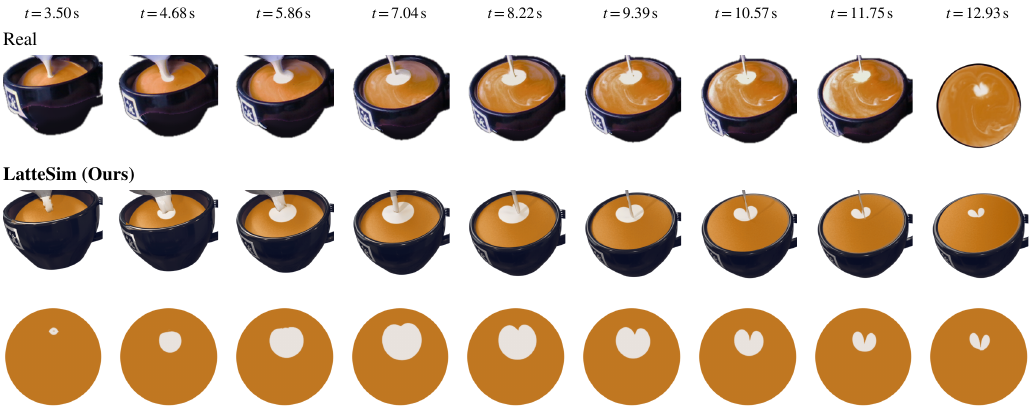}
\caption{\textbf{Entrainment during straight-line pouring.} A foam dot is deposited and then eroded by the continuing
stream. Recording (top), LatteSim rendered from the same camera (middle) and LatteSim's
visible-milk map (bottom) at the same nine instants.}
\label{fig:entrainment}
\end{figure*}

\paragraph{Calibration-sequence results.}
Figure~\ref{fig:calibration_results} shows the final states of the four calibration
actions with the reported parameters at the evaluation resolution: fixed-point
pouring, straight-line pouring, a single-push action, and oscillatory pouring, in
figure order. These are the final observation times used as targets in the
parameter-identification objective. The straight-line pouring sequence also
constrains entrainment (Fig.~\ref{fig:entrainment}).

\paragraph{Entrainment diagnostic.}
The straight-line pouring sequence constrains the entrainment coefficient $\kappa_e$
(Fig.~\ref{fig:entrainment}): the pour first deposits a dot of foam, and the continuing stream erodes that dot until the
pour ends. From top to
bottom the figure shows the recording (camera~1; cup, pitcher, stream and liquid surface segmented with SAM~3),
LatteSim rendered from that camera, and LatteSim's visible-milk map, at nine instants equally spaced from the first
white on the real surface to the end of the pour. LatteSim deposits the dot at the observed place and gradually removes
it; while it shrinks, the simulated dot is larger than the recorded one, and its remainder is cut by
the stream into two lobes, as in the recording.
At its largest the dot covers 9.9\,\% of the liquid surface in the recording and 16.8\,\% in LatteSim; near the end of
the pour, 5\,s later, 3.9\,\% and 3.5\,\% remain.

\subsection{Numerical configuration and runtime}
\label{app:numerical_configuration}

\paragraph{Simulation configuration.}
Table~\ref{tab:numerical_configuration} lists the settings of the reported runs; calibration and evaluation use the
same $512^2$ surface and pattern-map resolution.

\begin{table}[H]
\centering
\caption{\textbf{Numerical configuration.}}
\label{tab:numerical_configuration}
\scriptsize
\begin{tabularx}{\columnwidth}{@{}l>{\raggedright\arraybackslash}X@{}}
\toprule
Setting & Value \\
\midrule
Pouring grid & $112\times128\times64$, 2.5\,mm, fixed in $\mathcal{P}$ \\
Material points & 85k--100k, $1.953\times10^{-9}$\,m$^3$ each \\
Pouring time step & $2\times10^{-5}$\,s \\
Descriptor window, source step & $1/30$\,s, 4\,ms \\
Deposition kernel & quadratic B-spline, $h=1.25$\,mm \\
Surface grid & $512^2$ over $\pm47.44$\,mm (0.185\,mm) \\
Pattern map & $512^2$ over $\pm1.05R$ \\
CFL number & 0.8 on cell area/perimeter; $\Delta t\le2$\,ms \\
\bottomrule
\end{tabularx}
\end{table}

\paragraph{Rendering configuration.}
Pattern maps are resampled to $512^2$ for the metrics (Sec.~\ref{app:metrics}). Scene renders use the native camera
framing at four times its resolution, exposure $-0.7$ stops, for the figures.

\paragraph{Hardware, runtime, and determinism.}
Experiments ran on an Intel Core Ultra 7 265F workstation with 16\,GB of memory and an NVIDIA GeForce RTX~5080
(16\,GB); Python~3.12.7, NumPy~2.5.4, CuPy~14.2, and a development build of PyTorch~2.12 for the reverse pass. The pouring simulation takes
152--399\,s for 12.1--19.3\,s of simulated time (median 263\,s; the GPU was shared in the slower runs). The surface model
at $512^2$ takes 381--502\,s per run with six runs sharing the GPU, and 106\,s for Solid Heart with one other job on
it. Scene rendering is not included. The surface-block optimization took 5.3\,h. Repeating Solid Heart reproduces the reported maps
exactly (maximum difference 0).

\subsection{Shared parameters and test-time protocol}
\label{app:shared_parameters}

\paragraph{Shared model quantities.}
All sequences share the parameters of Tab.~\ref{tab:notation}, the CAD models, and the numerical configuration.
The four latte-art test runs use identical
values for every model parameter; none is set per pattern.

\paragraph{Sequence-specific measured inputs.}
For each latte-art surface prediction, the inputs are the pitcher and cup trajectories, a registration of the pitcher
trajectory, and the masses before and after the pour. The final mass sets the scale of the event volumes. The separate
pouring-dynamics validation uses the initial mass and trajectory only; its final weighing is evaluation data.

\paragraph{Test-time information boundary.}
Table~\ref{tab:test_time_information} separates inputs, simulated quantities and evaluation data.

\begin{table}[H]
\centering
\caption{\textbf{Information per latte-art sequence in the reported runs.}}
\label{tab:test_time_information}
\scriptsize
\begin{tabular}{@{}p{0.27\columnwidth}p{0.67\columnwidth}@{}}
\toprule
Category & Quantities \\
\midrule
Shared & model parameters, CAD models, numerics \\
Measured before or during the pour & initial mass, pitcher and cup trajectories, trajectory registration \\
Measured after the pour, used as input & final mass (volume scale) \\
Simulated & stream, timing and distribution of the discharge, impacts, surface pattern \\
Evaluation & final photograph \\
\bottomrule
\end{tabular}
\end{table}

\section{Baselines and evaluation protocol}
\label{app:baselines_evaluation}

\subsection{Comparison scope and common protocol}
\label{app:comparison_protocol}

We evaluate the baselines under two complementary comparison settings. The first
evaluates end-to-end action-conditioned prediction: LatteSim and FluidLab~(3D)
receive measured pouring motions and predict the resulting milk discharge and
surface pattern using their own pouring and receiving models. The second isolates
the receiving-side dynamics: FluidLab~(2D) and $\Phi$Flow~(2D) receive the same
rescaled first-crossing events predicted by LatteSim, including their time,
position, velocity, and volume. These two baselines do not receive LatteSim's
retention decisions, entrainment parameters, or surface-model parameters.
Table~\ref{tab:baseline_scope} summarizes the inputs, inflow sources, receiving
models, and comparison roles of the four methods.

\begin{table*}[t]
\centering
\caption{\textbf{Comparison scope.}}
\label{tab:baseline_scope}
\scriptsize
\setlength{\tabcolsep}{3pt}
\begin{tabularx}{\textwidth}{@{}lXXXX@{}}
\toprule
Method & Action input & Inflow & Receiving model & Comparison \\
\midrule
LatteSim & measured trajectories, registration, and weighings & MPM-predicted pour, volume-rescaled & layered surface model & action to pattern \\
FluidLab (3D) & measured pitcher motion and initial milk & independently predicted pour & 3-D MLS-MPM & action to pattern \\
FluidLab (2D) & -- & LatteSim first-crossing events & 3-D MLS-MPM with a 2-D surface readout & receiving-side dynamics \\
$\Phi$Flow (2D) & -- & LatteSim first-crossing events & depth-averaged 2-D fluid model & receiving-side dynamics \\
\bottomrule
\end{tabularx}
\end{table*}

All baseline parameters are selected using the same four elementary calibration
actions employed for LatteSim: fixed-point pouring, straight-line pouring,
oscillatory pouring, and a single-push action. The four novel latte-art test
sequences are excluded from parameter selection, and the selected configurations
remain fixed throughout evaluation.

For the three baselines, the receiving vessel is represented as a level cylindrical
cup with a radius of 46.19\,mm. Its initial liquid depth, ranging from 16.9 to
20.9\,mm, is calculated from the measured initial mass and the cup geometry. The
real cup tilt is not modeled. Input trajectories are low-pass filtered with a
0.5\,s window, and each baseline simulation begins 1.5\,s before the recorded
pouring action, except for Solid Heart, which begins 1.424\,s earlier. These
settings are shared across the four test patterns and are not adjusted for
individual actions.

\subsection{FluidLab (3D)}
\label{app:fluidlab_3d}

\paragraph{Implementation and adaptations.}
We use the public FluidLab implementation~\cite{xian2023fluidlab} without
modifying its solver source. External adapters provide collision proxies for the
pitcher and cup, configure the material properties, refine the simulation
substeps, and apply a Froude-based time mapping between the recorded and simulated
motions. This configuration retains FluidLab's original three-dimensional
MLS-MPM formulation while allowing it to receive the measured pitcher trajectory
and the experiment-specific initial liquid volume.

\paragraph{Action and injection interface.}
FluidLab~(3D) performs end-to-end action-to-pattern prediction without a prescribed
inflow or external particle injector. The solver is initialized with milk
particles corresponding to the measured initial volume and receives the measured
pose sequence of the pitcher relative to the cup. It then predicts the internal
milk motion, discharge from the pitcher, and subsequent interaction with the
coffee. To keep the pitcher within the finite simulation domain, its approach and
departure segments are shifted inward by 6--17\,cm, while the pouring portion of
the measured motion is retained. For Solid Heart, Stacked Tulip, Layered Heart,
and Swan, FluidLab predicts discharged volumes of 169, 133, 150, and 154\,mL,
respectively, compared with measured volumes of 162.8, 140.8, 161.6, and
158.3\,mL.

\paragraph{Configuration and calibration.}
The simulation domain contains $144^3$ cells with a grid spacing of 2.5\,mm,
and the selected configuration uses 0.086\,ms substeps. Coffee particles are
sampled 1.4 times more coarsely than milk particles because the solver loses
pressure stability above approximately $1.5\times10^5$ particles. Using the four
elementary calibration actions, we manually vary the friction coefficients, the
FluidLab viscosity parameter over 10--1000, the coffee density over 0.65--0.93,
and the substep size. The selected configuration uses a coffee density of 0.80,
a viscosity parameter of 160 for both liquids, zero pitcher friction, and half of
the initial substep size. These values are then held fixed for all four latte-art
test sequences.

\subsection{Receiving-side baselines}
\label{app:surface_baselines}

\paragraph{Model construction.}
FluidLab~(2D) and $\Phi$Flow~(2D) isolate the receiving-side dynamics after
the milk enters the cup. Neither method predicts the internal pitcher flow or
discharge; both receive the same impact events generated by LatteSim.
``FluidLab~(2D)'' still uses FluidLab's three-dimensional MLS-MPM solver in the
cup, on a $64^3$ grid with 1.95\,mm spacing. Only its readout is two-dimensional:
for each vertical grid column, the milk fraction in the uppermost 4\,mm of liquid
is used as the surface pattern. $\Phi$Flow~(2D) uses the public $\Phi$Flow
implementation~\cite{holl2024bf} to solve a depth-averaged, incompressible layer
on a $128^2$ grid with 0.78\,mm spacing and $\Delta t=2$\,ms. The milk fraction
is transported with MacCormack advection, velocity with semi-Lagrangian advection,
and the pressure projection treats the inflow as a divergence source. A linear
drag term represents unresolved momentum dissipation.

\paragraph{Shared inflow interface.}
Both methods receive the same volume-rescaled first-crossing events used by
LatteSim. Each event provides its impact time, position and velocity relative to
the cup, and milk volume. Neither baseline receives LatteSim's surface-retention
decisions, entrainment parameters, or other surface-model parameters, so the
comparison reflects differences between the receiving-side models. FluidLab~(2D)
converts the events in each injection window into particles created 0.75\,mm above
the surface while preserving the window's total volume, centroid, and all three
velocity components. $\Phi$Flow~(2D) distributes the events with a normalized
quadratic B-spline of 2.5\,mm bandwidth as sources of volume, milk content, and
horizontal momentum. Its two-dimensional formulation cannot receive normal
momentum. To compensate for a 5--13\,\% loss of milk content during numerical
advection, the total milk content is corrected at each step to match the
cumulative received amount.

\subsection{Evaluation protocol and metrics}
\label{app:metrics}

\paragraph{Evaluation-frame selection.}
All methods are evaluated with the same script by comparing their final output
with the registered photograph of the finished cup. For FluidLab~(3D), the final
output occurs approximately 1.1\,s after the recorded action ends. Evaluating its
frame at the end of the action instead changes its scores by at most 0.011 in
S-measure, 0.22\,mm in BCD, 0.040 in SSIM, and 0.24\,dB in PSNR, without changing
any method ranking.

\paragraph{Registration and common preprocessing.}
Let $P$ denote a predicted visible-milk map and $Y$ the visible-milk mask extracted
from the registered photograph. All predicted maps and photographs are registered
to a common evaluation disc of diameter 92.4\,mm. LatteSim's reference disc is scaled
to this evaluation disc, and $\Omega$ denotes the valid photographed region within it. Baseline maps are
recovered from their two-colour output frames. Each metric is computed independently
for every test pattern and then averaged over the four patterns.

\paragraph{Metric definitions.}
\emph{S-measure}~\cite{fan2017smeasure} evaluates the agreement between the soft
prediction $P$ and binary target $Y$ as
$S=\tfrac12S_o+\tfrac12S_r$, where $S_o$ and $S_r$ are the object-aware and
region-aware terms, respectively.

\emph{Boundary Chamfer distance (BCD)} evaluates contour alignment. Before
extracting the boundaries, dark lines thinner than 1.2\,mm are closed in both
$P>0.5$ and $Y$. With boundary sets $\partial P$ and $\partial Y$, and
$d(\mathbf{a},B)$ denoting the distance in millimetres from point $\mathbf{a}$
to its nearest point in set $B$, the symmetric distance is
\begin{equation}
\begin{split}
\mathrm{BCD}&={}\frac{1}{2\lvert\partial P\rvert}\sum_{\mathbf{a}\in\partial P}d(\mathbf{a},\partial Y)\\
&+\frac{1}{2\lvert\partial Y\rvert}\sum_{\mathbf{b}\in\partial Y}d(\mathbf{b},\partial P).
\end{split}
\label{eq:bcd_definition}
\end{equation}
BCD is undefined if no pixel of $P$ exceeds 0.5.

\emph{SSIM}~\cite{wang2004ssim} is computed between $P$ and $Y$ as single-channel
images with dynamic range 1, using an $11\times11$ Gaussian window with
$\sigma=1.5$. The local scores are averaged over $\Omega$.

\emph{PSNR} evaluates image-level appearance. We convert the predicted map into
a colour image as $\hat I=\mathbf{c}_c(1-P)+\mathbf{c}_mP$, where
$\mathbf{c}_c$ and $\mathbf{c}_m$ are the median crema and milk colours measured
from photograph pixels at least 1\,mm from the mask boundary. PSNR is then
computed over all three colour channels and $\Omega$ as
$10\log_{10}(255^2/\mathrm{MSE})$.

\paragraph{Reference predictors and reported values.}
Table~\ref{tab:metric_summary} includes two simple predictors to contextualize the
scale of each metric: an empty-cup prediction and a disc matched to the area and
centroid of the photographed pattern. The latter uses target information and is
included only as a reference rather than as a predictive baseline.

\begin{table}[t]
\centering
\caption{\textbf{Metrics and reference scores.} Values are averaged over the four
test patterns. The reference disc is matched to the area and centroid of the
photographed pattern and therefore uses target information.}
\label{tab:metric_summary}
\scriptsize
\setlength{\tabcolsep}{2.5pt}
\begin{tabular}{@{}lllccc@{}}
\toprule
Metric & Compares & Better & Empty cup & Disc & LatteSim \\
\midrule
S & $P$, $Y$ & higher & 0.390 & 0.750 & 0.794 \\
BCD (mm) & boundaries & lower & -- & 3.45 & 2.68 \\
SSIM & $P$, $Y$ & higher & 0.715 & 0.795 & 0.757 \\
PSNR (dB) & $\hat I$, photo & higher & 16.74 & 20.49 & 21.34 \\
\bottomrule
\end{tabular}
\end{table}
For completeness, the S-measure / BCD / SSIM / PSNR values reported in the main
paper are 0.878 / 2.21 / 0.875 / 23.03 for Solid Heart; 0.750 / 1.78 / 0.763 /
19.71 for Stacked Tulip; 0.798 / 3.20 / 0.710 / 22.02 for Layered Heart; and
0.748 / 3.52 / 0.679 / 20.59 for Swan. BCD is reported in millimetres and PSNR
in decibels.

\section{Additional qualitative results}
\label{app:additional_results}

This section provides additional qualitative results through four supplementary
videos and extended temporal comparisons. The videos show the continuous evolution
of the recorded and simulated pours, covering the overall LatteSim pipeline,
pouring-dynamics validation, entrainment during an elementary calibration action,
and predictions for the four novel latte-art patterns. The subsequent frame-by-frame
comparisons complement these videos by enabling closer inspection of pattern
formation and comparison with the baselines at selected times.

\subsection{Supplementary videos}
\label{app:supplementary_videos}

Four supplementary videos accompany the paper. Together, they present the complete
LatteSim pipeline and provide continuous-time results that complement the selected
frames shown in the main paper and supplementary figures.

\paragraph{Video S1: LatteSim overview.}
This video summarizes the motivation and three design principles underlying
LatteSim: physical expressiveness, visual calibratability, and predictive
generalizability. It then presents the data-acquisition setup, measured motion
trajectories, the three simulation modules, parameter calibration from elementary
interactions, pouring-dynamics validation, and predictions for the four novel
latte-art patterns.

\paragraph{Video S2: Pouring-dynamics validation.}
This video presents the four validation pours: slow steady pouring, fast steady
pouring, fast pouring with decaying flow, and lateral oscillation followed by rapid
emptying. For each sequence, the recorded and simulated streams are shown alongside
the evolving cumulative-volume curves. The comparison illustrates how LatteSim
predicts action-dependent discharge directly from measured pitcher motion.

\paragraph{Video S3: Entrainment during straight-line pouring.}
This video shows an elementary calibration action used to examine the modeled
entrainment process. The pour initially deposits a visible foam region, which is
subsequently eroded and deformed by the continuing stream. Recorded views, LatteSim
scene renderings, and simulated top-view pattern maps are shown synchronously.

\paragraph{Video S4: Predictions for novel latte-art patterns.}
This video shows the complete evolution of the Solid Heart, Stacked Tulip, Layered
Heart, and Swan test sequences. For each pattern, synchronized multi-view recordings
are presented together with LatteSim scene renderings and the simulated top-view
visible-milk map. All four predictions use the same calibrated parameters, with no
pattern-specific parameter adjustment.

\subsection{Extended temporal comparisons}
\label{app:complete_temporal_results}

\begin{figure*}[p]
\centering
\includegraphics[width=\textwidth]{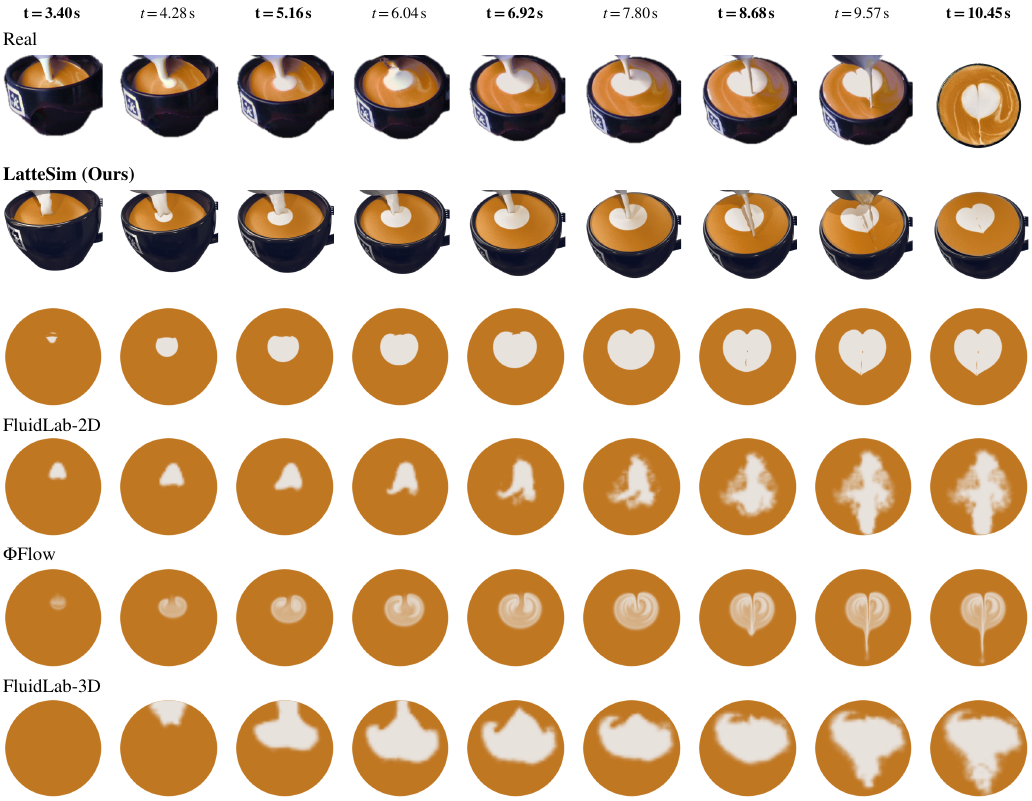}
\caption{\textbf{Solid Heart, temporal evolution.} Bold instants are those of the main paper. In the recording a round
white region appears ahead of the stream, grows through the deposition, and is drawn through into a heart with a thin
tail. LatteSim reproduces the compact growing region, the notch, and the point of the heart. $\Phi$Flow produces a tail
with a diffuse, marbled interior; both FluidLab
configurations give irregular regions without a notch.}
\label{fig:temporal_solid_heart}
\end{figure*}

\begin{figure*}[p]
\centering
\includegraphics[width=\textwidth]{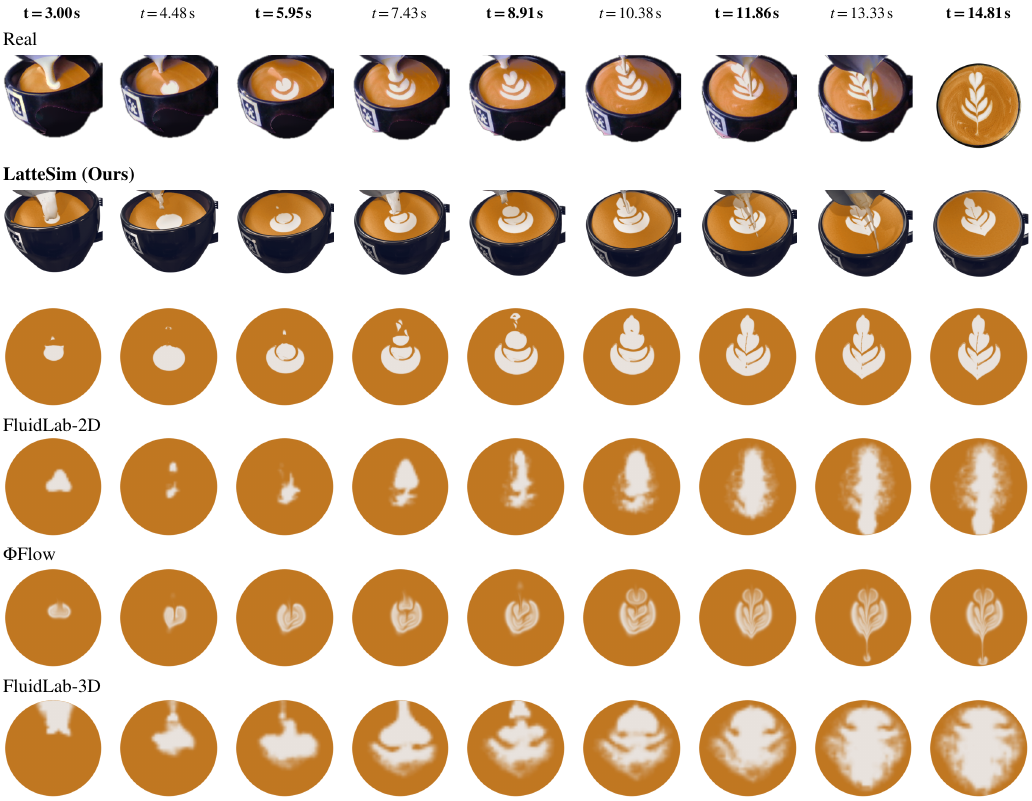}
\caption{\textbf{Stacked Tulip, temporal evolution.} Bold instants are those of the main paper. Successive pushes add
elements behind the earlier ones and bend them into crescents. LatteSim places each new element behind the earlier
ones, bends these into crescents with crema gaps between them, and ends with the small element on top. The baselines do
not keep the elements separate at the observed scale.}
\label{fig:temporal_stacked_heart}
\end{figure*}

\begin{figure*}[p]
\centering
\includegraphics[width=\textwidth]{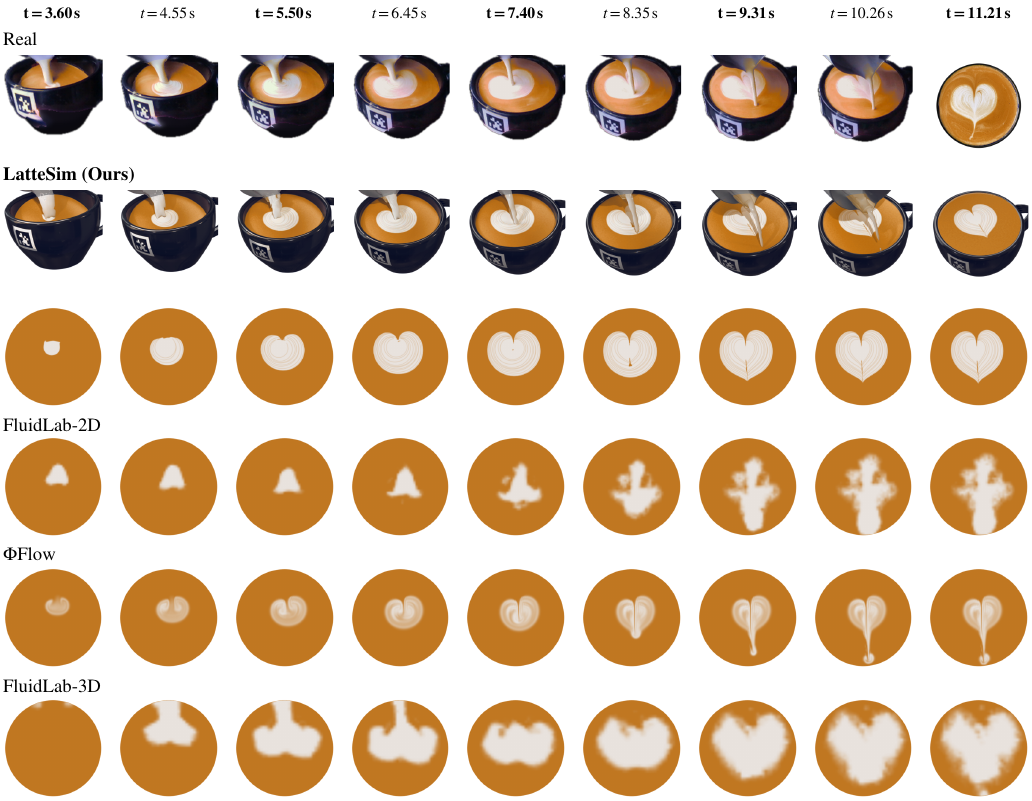}
\caption{\textbf{Layered Heart, temporal evolution.} Bold instants are those of the main paper. Curved layers appear
early in the oscillatory pour, are carried outwards as the heart grows, and are bent towards the axis by the final
draw-through. LatteSim reproduces the broad outward motion and final bend while preserving the main layered structure.
$\Phi$Flow forms a tail but few distinct layers; the FluidLab configurations form none.}
\label{fig:temporal_layered_heart}
\end{figure*}

\begin{figure*}[p]
\centering
\includegraphics[width=\textwidth]{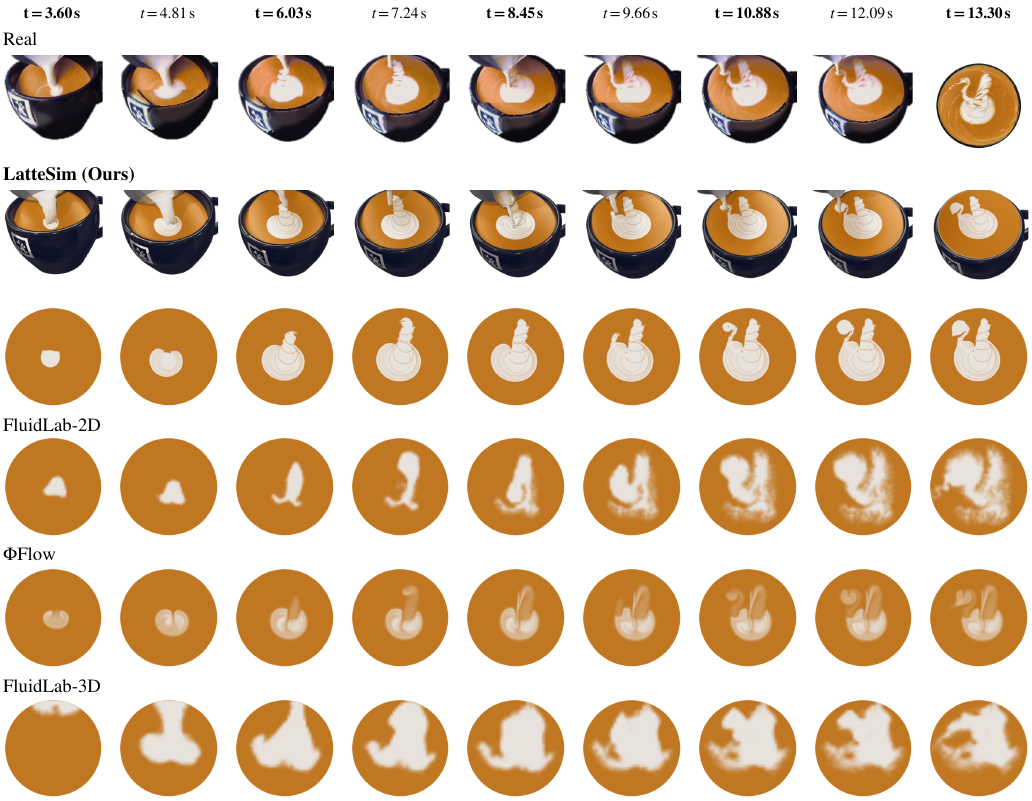}
\caption{\textbf{Swan, temporal evolution.} Bold instants are those of the main paper. The body forms first, the wing
during the retreating oscillatory pour, and the neck and head in the last pour. LatteSim reproduces their order and
placement: the body shows rings and the wing a sequence of bands. $\Phi$Flow also places the body, wing, and head,
faintly and diffusely; the FluidLab configurations merge them.}
\label{fig:temporal_swan}
\end{figure*}

Figures~\ref{fig:temporal_solid_heart}--\ref{fig:temporal_swan} provide extended
temporal comparisons for the Solid Heart, Stacked Tulip, Layered Heart, and Swan
test sequences. Together with Video~S4, these figures show how successive pouring
motions produce milk deposition, surface transport, and pattern deformation over
time. The continuous video presents the overall evolution, while the figures
provide selected frames for closer comparison of LatteSim with the real
observations and the three baselines.

Each figure contains six rows. From top to bottom, they show the real recording,
LatteSim scene rendering, LatteSim visible-milk map, FluidLab~(2D),
$\Phi$Flow~(2D), and FluidLab~(3D). In the recorded row, only the cup, pitcher,
milk stream, and liquid surface are retained after segmentation with SAM~3. The
last tile in this row shows the registered top-view photograph of the finished cup.
The LatteSim scene rendering and visible-milk map are generated from the same
simulated state.

Nine instants are sampled uniformly from the first appearance of visible milk on
the recorded surface to the end of the pour. The timestamps shown in bold
correspond to the five representative instants included in the main paper. All
rows follow the time axis of the recording, and the nearest available baseline
frame is used at each instant. The two receiving-model baselines terminate up to
0.7\,s before the recorded pour ends; when a requested instant occurs after their
final output, the last available frame is repeated. The following figure captions
discuss the formation process, the structures reproduced by LatteSim, and the
remaining pattern-specific discrepancies.

\FloatBarrier
\clearpage

\iftoggle{showchecklist}{%
  \clearpage
  \section*{NeurIPS Paper Checklist}


\begin{enumerate}

\item {\bf Claims}
    \item[] Question: Do the main claims made in the abstract and introduction accurately reflect the paper's contributions and scope?
    \item[] Answer: \answerTODO{} 
    \item[] Justification: \justificationTODO{}
    \item[] Guidelines:
    \begin{itemize}
        \item The answer \answerNA{} means that the abstract and introduction do not include the claims made in the paper.
        \item The abstract and/or introduction should clearly state the claims made, including the contributions made in the paper and important assumptions and limitations. A \answerNo{} or \answerNA{} answer to this question will not be perceived well by the reviewers. 
        \item The claims made should match theoretical and experimental results, and reflect how much the results can be expected to generalize to other settings. 
        \item It is fine to include aspirational goals as motivation as long as it is clear that these goals are not attained by the paper. 
    \end{itemize}

\item {\bf Limitations}
    \item[] Question: Does the paper discuss the limitations of the work performed by the authors?
    \item[] Answer: \answerTODO{} 
    \item[] Justification: \justificationTODO{}
    \item[] Guidelines:
    \begin{itemize}
        \item The answer \answerNA{} means that the paper has no limitation while the answer \answerNo{} means that the paper has limitations, but those are not discussed in the paper. 
        \item The authors are encouraged to create a separate ``Limitations'' section in their paper.
        \item The paper should point out any strong assumptions and how robust the results are to violations of these assumptions (e.g., independence assumptions, noiseless settings, model well-specification, asymptotic approximations only holding locally). The authors should reflect on how these assumptions might be violated in practice and what the implications would be.
        \item The authors should reflect on the scope of the claims made, e.g., if the approach was only tested on a few datasets or with a few runs. In general, empirical results often depend on implicit assumptions, which should be articulated.
        \item The authors should reflect on the factors that influence the performance of the approach. For example, a facial recognition algorithm may perform poorly when image resolution is low or images are taken in low lighting. Or a speech-to-text system might not be used reliably to provide closed captions for online lectures because it fails to handle technical jargon.
        \item The authors should discuss the computational efficiency of the proposed algorithms and how they scale with dataset size.
        \item If applicable, the authors should discuss possible limitations of their approach to address problems of privacy and fairness.
        \item While the authors might fear that complete honesty about limitations might be used by reviewers as grounds for rejection, a worse outcome might be that reviewers discover limitations that aren't acknowledged in the paper. The authors should use their best judgment and recognize that individual actions in favor of transparency play an important role in developing norms that preserve the integrity of the community. Reviewers will be specifically instructed to not penalize honesty concerning limitations.
    \end{itemize}

\item {\bf Theory assumptions and proofs}
    \item[] Question: For each theoretical result, does the paper provide the full set of assumptions and a complete (and correct) proof?
    \item[] Answer: \answerTODO{} 
    \item[] Justification: \justificationTODO{}
    \item[] Guidelines:
    \begin{itemize}
        \item The answer \answerNA{} means that the paper does not include theoretical results. 
        \item All the theorems, formulas, and proofs in the paper should be numbered and cross-referenced.
        \item All assumptions should be clearly stated or referenced in the statement of any theorems.
        \item The proofs can either appear in the main paper or the supplemental material, but if they appear in the supplemental material, the authors are encouraged to provide a short proof sketch to provide intuition. 
        \item Inversely, any informal proof provided in the core of the paper should be complemented by formal proofs provided in appendix or supplemental material.
        \item Theorems and Lemmas that the proof relies upon should be properly referenced. 
    \end{itemize}

    \item {\bf Experimental result reproducibility}
    \item[] Question: Does the paper fully disclose all the information needed to reproduce the main experimental results of the paper to the extent that it affects the main claims and/or conclusions of the paper (regardless of whether the code and data are provided or not)?
    \item[] Answer: \answerTODO{} 
    \item[] Justification: \justificationTODO{}
    \item[] Guidelines:
    \begin{itemize}
        \item The answer \answerNA{} means that the paper does not include experiments.
        \item If the paper includes experiments, a \answerNo{} answer to this question will not be perceived well by the reviewers: Making the paper reproducible is important, regardless of whether the code and data are provided or not.
        \item If the contribution is a dataset and\slash or model, the authors should describe the steps taken to make their results reproducible or verifiable. 
        \item Depending on the contribution, reproducibility can be accomplished in various ways. For example, if the contribution is a novel architecture, describing the architecture fully might suffice, or if the contribution is a specific model and empirical evaluation, it may be necessary to either make it possible for others to replicate the model with the same dataset, or provide access to the model. In general. releasing code and data is often one good way to accomplish this, but reproducibility can also be provided via detailed instructions for how to replicate the results, access to a hosted model (e.g., in the case of a large language model), releasing of a model checkpoint, or other means that are appropriate to the research performed.
        \item While NeurIPS does not require releasing code, the conference does require all submissions to provide some reasonable avenue for reproducibility, which may depend on the nature of the contribution. For example
        \begin{enumerate}
            \item If the contribution is primarily a new algorithm, the paper should make it clear how to reproduce that algorithm.
            \item If the contribution is primarily a new model architecture, the paper should describe the architecture clearly and fully.
            \item If the contribution is a new model (e.g., a large language model), then there should either be a way to access this model for reproducing the results or a way to reproduce the model (e.g., with an open-source dataset or instructions for how to construct the dataset).
            \item We recognize that reproducibility may be tricky in some cases, in which case authors are welcome to describe the particular way they provide for reproducibility. In the case of closed-source models, it may be that access to the model is limited in some way (e.g., to registered users), but it should be possible for other researchers to have some path to reproducing or verifying the results.
        \end{enumerate}
    \end{itemize}

\item {\bf Open access to data and code}
    \item[] Question: Does the paper provide open access to the data and code, with sufficient instructions to faithfully reproduce the main experimental results, as described in supplemental material?
    \item[] Answer: \answerTODO{} 
    \item[] Justification: \justificationTODO{}
    \item[] Guidelines:
    \begin{itemize}
        \item The answer \answerNA{} means that paper does not include experiments requiring code.
        \item Please see the NeurIPS code and data submission guidelines (\url{https://neurips.cc/public/guides/CodeSubmissionPolicy}) for more details.
        \item While we encourage the release of code and data, we understand that this might not be possible, so \answerNo{} is an acceptable answer. Papers cannot be rejected simply for not including code, unless this is central to the contribution (e.g., for a new open-source benchmark).
        \item The instructions should contain the exact command and environment needed to run to reproduce the results. See the NeurIPS code and data submission guidelines (\url{https://neurips.cc/public/guides/CodeSubmissionPolicy}) for more details.
        \item The authors should provide instructions on data access and preparation, including how to access the raw data, preprocessed data, intermediate data, and generated data, etc.
        \item The authors should provide scripts to reproduce all experimental results for the new proposed method and baselines. If only a subset of experiments are reproducible, they should state which ones are omitted from the script and why.
        \item At submission time, to preserve anonymity, the authors should release anonymized versions (if applicable).
        \item Providing as much information as possible in supplemental material (appended to the paper) is recommended, but including URLs to data and code is permitted.
    \end{itemize}

\item {\bf Experimental setting/details}
    \item[] Question: Does the paper specify all the training and test details (e.g., data splits, hyperparameters, how they were chosen, type of optimizer) necessary to understand the results?
    \item[] Answer: \answerTODO{} 
    \item[] Justification: \justificationTODO{}
    \item[] Guidelines:
    \begin{itemize}
        \item The answer \answerNA{} means that the paper does not include experiments.
        \item The experimental setting should be presented in the core of the paper to a level of detail that is necessary to appreciate the results and make sense of them.
        \item The full details can be provided either with the code, in appendix, or as supplemental material.
    \end{itemize}

\item {\bf Experiment statistical significance}
    \item[] Question: Does the paper report error bars suitably and correctly defined or other appropriate information about the statistical significance of the experiments?
    \item[] Answer: \answerTODO{} 
    \item[] Justification: \justificationTODO{}
    \item[] Guidelines:
    \begin{itemize}
        \item The answer \answerNA{} means that the paper does not include experiments.
        \item The authors should answer \answerYes{} if the results are accompanied by error bars, confidence intervals, or statistical significance tests, at least for the experiments that support the main claims of the paper.
        \item The factors of variability that the error bars are capturing should be clearly stated (for example, train/test split, initialization, random drawing of some parameter, or overall run with given experimental conditions).
        \item The method for calculating the error bars should be explained (closed form formula, call to a library function, bootstrap, etc.)
        \item The assumptions made should be given (e.g., Normally distributed errors).
        \item It should be clear whether the error bar is the standard deviation or the standard error of the mean.
        \item It is OK to report 1-sigma error bars, but one should state it. The authors should preferably report a 2-sigma error bar than state that they have a 96\% CI, if the hypothesis of Normality of errors is not verified.
        \item For asymmetric distributions, the authors should be careful not to show in tables or figures symmetric error bars that would yield results that are out of range (e.g., negative error rates).
        \item If error bars are reported in tables or plots, the authors should explain in the text how they were calculated and reference the corresponding figures or tables in the text.
    \end{itemize}

\item {\bf Experiments compute resources}
    \item[] Question: For each experiment, does the paper provide sufficient information on the computer resources (type of compute workers, memory, time of execution) needed to reproduce the experiments?
    \item[] Answer: \answerTODO{} 
    \item[] Justification: \justificationTODO{}
    \item[] Guidelines:
    \begin{itemize}
        \item The answer \answerNA{} means that the paper does not include experiments.
        \item The paper should indicate the type of compute workers CPU or GPU, internal cluster, or cloud provider, including relevant memory and storage.
        \item The paper should provide the amount of compute required for each of the individual experimental runs as well as estimate the total compute. 
        \item The paper should disclose whether the full research project required more compute than the experiments reported in the paper (e.g., preliminary or failed experiments that didn't make it into the paper). 
    \end{itemize}
    
\item {\bf Code of ethics}
    \item[] Question: Does the research conducted in the paper conform, in every respect, with the NeurIPS Code of Ethics \url{https://neurips.cc/public/EthicsGuidelines}?
    \item[] Answer: \answerTODO{} 
    \item[] Justification: \justificationTODO{}
    \item[] Guidelines:
    \begin{itemize}
        \item The answer \answerNA{} means that the authors have not reviewed the NeurIPS Code of Ethics.
        \item If the authors answer \answerNo, they should explain the special circumstances that require a deviation from the Code of Ethics.
        \item The authors should make sure to preserve anonymity (e.g., if there is a special consideration due to laws or regulations in their jurisdiction).
    \end{itemize}

\item {\bf Broader impacts}
    \item[] Question: Does the paper discuss both potential positive societal impacts and negative societal impacts of the work performed?
    \item[] Answer: \answerTODO{} 
    \item[] Justification: \justificationTODO{}
    \item[] Guidelines:
    \begin{itemize}
        \item The answer \answerNA{} means that there is no societal impact of the work performed.
        \item If the authors answer \answerNA{} or \answerNo, they should explain why their work has no societal impact or why the paper does not address societal impact.
        \item Examples of negative societal impacts include potential malicious or unintended uses (e.g., disinformation, generating fake profiles, surveillance), fairness considerations (e.g., deployment of technologies that could make decisions that unfairly impact specific groups), privacy considerations, and security considerations.
        \item The conference expects that many papers will be foundational research and not tied to particular applications, let alone deployments. However, if there is a direct path to any negative applications, the authors should point it out. For example, it is legitimate to point out that an improvement in the quality of generative models could be used to generate Deepfakes for disinformation. On the other hand, it is not needed to point out that a generic algorithm for optimizing neural networks could enable people to train models that generate Deepfakes faster.
        \item The authors should consider possible harms that could arise when the technology is being used as intended and functioning correctly, harms that could arise when the technology is being used as intended but gives incorrect results, and harms following from (intentional or unintentional) misuse of the technology.
        \item If there are negative societal impacts, the authors could also discuss possible mitigation strategies (e.g., gated release of models, providing defenses in addition to attacks, mechanisms for monitoring misuse, mechanisms to monitor how a system learns from feedback over time, improving the efficiency and accessibility of ML).
    \end{itemize}
    
\item {\bf Safeguards}
    \item[] Question: Does the paper describe safeguards that have been put in place for responsible release of data or models that have a high risk for misuse (e.g., pre-trained language models, image generators, or scraped datasets)?
    \item[] Answer: \answerTODO{} 
    \item[] Justification: \justificationTODO{}
    \item[] Guidelines:
    \begin{itemize}
        \item The answer \answerNA{} means that the paper poses no such risks.
        \item Released models that have a high risk for misuse or dual-use should be released with necessary safeguards to allow for controlled use of the model, for example by requiring that users adhere to usage guidelines or restrictions to access the model or implementing safety filters. 
        \item Datasets that have been scraped from the Internet could pose safety risks. The authors should describe how they avoided releasing unsafe images.
        \item We recognize that providing effective safeguards is challenging, and many papers do not require this, but we encourage authors to take this into account and make a best faith effort.
    \end{itemize}

\item {\bf Licenses for existing assets}
    \item[] Question: Are the creators or original owners of assets (e.g., code, data, models), used in the paper, properly credited and are the license and terms of use explicitly mentioned and properly respected?
    \item[] Answer: \answerTODO{} 
    \item[] Justification: \justificationTODO{}
    \item[] Guidelines:
    \begin{itemize}
        \item The answer \answerNA{} means that the paper does not use existing assets.
        \item The authors should cite the original paper that produced the code package or dataset.
        \item The authors should state which version of the asset is used and, if possible, include a URL.
        \item The name of the license (e.g., CC-BY 4.0) should be included for each asset.
        \item For scraped data from a particular source (e.g., website), the copyright and terms of service of that source should be provided.
        \item If assets are released, the license, copyright information, and terms of use in the package should be provided. For popular datasets, \url{paperswithcode.com/datasets} has curated licenses for some datasets. Their licensing guide can help determine the license of a dataset.
        \item For existing datasets that are re-packaged, both the original license and the license of the derived asset (if it has changed) should be provided.
        \item If this information is not available online, the authors are encouraged to reach out to the asset's creators.
    \end{itemize}

\item {\bf New assets}
    \item[] Question: Are new assets introduced in the paper well documented and is the documentation provided alongside the assets?
    \item[] Answer: \answerTODO{} 
    \item[] Justification: \justificationTODO{}
    \item[] Guidelines:
    \begin{itemize}
        \item The answer \answerNA{} means that the paper does not release new assets.
        \item Researchers should communicate the details of the dataset\slash code\slash model as part of their submissions via structured templates. This includes details about training, license, limitations, etc. 
        \item The paper should discuss whether and how consent was obtained from people whose asset is used.
        \item At submission time, remember to anonymize your assets (if applicable). You can either create an anonymized URL or include an anonymized zip file.
    \end{itemize}

\item {\bf Crowdsourcing and research with human subjects}
    \item[] Question: For crowdsourcing experiments and research with human subjects, does the paper include the full text of instructions given to participants and screenshots, if applicable, as well as details about compensation (if any)? 
    \item[] Answer: \answerTODO{} 
    \item[] Justification: \justificationTODO{}
    \item[] Guidelines:
    \begin{itemize}
        \item The answer \answerNA{} means that the paper does not involve crowdsourcing nor research with human subjects.
        \item Including this information in the supplemental material is fine, but if the main contribution of the paper involves human subjects, then as much detail as possible should be included in the main paper. 
        \item According to the NeurIPS Code of Ethics, workers involved in data collection, curation, or other labor should be paid at least the minimum wage in the country of the data collector. 
    \end{itemize}

\item {\bf Institutional review board (IRB) approvals or equivalent for research with human subjects}
    \item[] Question: Does the paper describe potential risks incurred by study participants, whether such risks were disclosed to the subjects, and whether Institutional Review Board (IRB) approvals (or an equivalent approval/review based on the requirements of your country or institution) were obtained?
    \item[] Answer: \answerTODO{} 
    \item[] Justification: \justificationTODO{}
    \item[] Guidelines:
    \begin{itemize}
        \item The answer \answerNA{} means that the paper does not involve crowdsourcing nor research with human subjects.
        \item Depending on the country in which research is conducted, IRB approval (or equivalent) may be required for any human subjects research. If you obtained IRB approval, you should clearly state this in the paper. 
        \item We recognize that the procedures for this may vary significantly between institutions and locations, and we expect authors to adhere to the NeurIPS Code of Ethics and the guidelines for their institution. 
        \item For initial submissions, do not include any information that would break anonymity (if applicable), such as the institution conducting the review.
    \end{itemize}

\item {\bf Declaration of LLM usage}
    \item[] Question: Does the paper describe the usage of LLMs if it is an important, original, or non-standard component of the core methods in this research? Note that if the LLM is used only for writing, editing, or formatting purposes and does \emph{not} impact the core methodology, scientific rigor, or originality of the research, declaration is not required.
    \item[] Answer: \answerTODO{} 
    \item[] Justification: \justificationTODO{}
    \item[] Guidelines:
    \begin{itemize}
        \item The answer \answerNA{} means that the core method development in this research does not involve LLMs as any important, original, or non-standard components.
        \item Please refer to our LLM policy in the NeurIPS handbook for what should or should not be described.
    \end{itemize}

\end{enumerate}%
}{}

\end{document}